\documentclass[11pt,letterpaper]{arxiv}
\usepackage{embodiverse-gott}
\usepackage{longtable}
\newcolumntype{L}[1]{>{\raggedright\arraybackslash}p{#1}}
\title{EmbodiVerse: Benchmarking General Physical Intelligence for Open-World Embodiments}
\newcommand{\PaperWebsite}{https://embodiverse.github.io}

\author[1,12*]{\mbox{Chengyang Li}}
\author[1*]{\mbox{Bai Xu}}
\author[1,21*]{\mbox{Chi Su}}
\author[1,21]{\mbox{Anqi Li}}
\author[1,20]{\mbox{Haowen Sun}}
\author[1]{\mbox{Kui Wu}}
\author[1]{\mbox{Li Lin}}
\author[1,20]{\mbox{Yiming Shi}}
\author[1]{\mbox{Jinshan Ren}}
\author[19]{\mbox{Fengrui Tian}}
\author[7]{\mbox{Chenhao Li}}
\author[6]{\mbox{Maximilian Schmitz}}
\author[5]{\mbox{Zhiyang Dou}}
\author[22]{\mbox{Zhen Wu}}
\author[4]{\mbox{Zihan Wang}}
\author[4]{\mbox{Shuangyu Xie}}
\author[4]{\mbox{Kaiyuan Chen}}
\author[4]{\mbox{Yuxin Chen}}
\author[2]{\mbox{Thomas Tian}}
\author[2]{\mbox{Boris Ivanovic}}
\author[3,10]{\mbox{Yi Ru Wang}}
\author[15]{\mbox{Kolento Hou}}
\author[23]{\mbox{Yuxuan Kuang}}
\author[9]{\mbox{Xiangtong Yao}}
\author[13]{\mbox{Yi Xie}}
\author[16]{\mbox{Jiahui Lei}}
\author[12]{\mbox{Wentao Zhu}}
\author[21]{\mbox{Yizhou Wang}}
\author[20]{\mbox{Mingsheng Long}}
\author[20]{\mbox{Yueqi Duan}}
\author[17]{\mbox{Mingyu Ding}}
\author[11]{\mbox{Alois Knoll}}
\author[18]{\mbox{Jan Peters}}
\author[8]{\mbox{Danica Kragic}}
\author[6]{\mbox{Aude Billard}}
\author[7]{\mbox{Robert Katzschmann}}
\author[14]{\mbox{Dhruv Shah}}
\author[5]{\mbox{Wojciech Matusik}}
\author[2,22]{\mbox{Marco Pavone}}
\author[10]{\mbox{Abhishek Gupta}}
\author[3,10]{\mbox{Dieter Fox}}
\author[4]{\mbox{Masayoshi Tomizuka}}
\author[4]{\mbox{Ken Goldberg}}
\author[4]{\mbox{Jitendra Malik}}
\author[2]{\mbox{Zhaoshuo Li}}
\author[22]{\mbox{C. Karen Liu}}
\author[22]{\mbox{Jiajun Wu}}
\author[9]{\mbox{Jianfei Yang}}
\author[22]{\mbox{Shuran Song}}
\author[2]{\mbox{Linxi “Jim” Fan}}
\author[2]{\mbox{Ming-Yu Liu}}
\author[4]{\mbox{Pieter Abbeel}}
\author[1,20]{\mbox{Jialong Wu}}
\author[1,20]{\mbox{Fangfu Liu}}
\author[1,21\textdagger]{\mbox{Jiangran Lyu}}

\affil[1]{\mbox{MirroS}}
\affil[2]{\mbox{NVIDIA}}
\affil[3]{\mbox{Allen Institute for AI}}
\affil[4]{\mbox{University of California, Berkeley}}
\affil[5]{\mbox{Massachusetts Institute of Technology}}
\affil[6]{\mbox{EPFL}}
\affil[7]{\mbox{ETH Zurich}}
\affil[8]{\mbox{KTH Royal Institute of Technology}}
\affil[9]{\mbox{Nanyang Technological University, Singapore}}
\affil[10]{\mbox{University of Washington}}
\affil[11]{\mbox{Technical University of Munich}}
\affil[12]{\mbox{Eastern Institute of Technology, Ningbo}}
\affil[13]{\mbox{Duke-NUS Medical School}}
\affil[14]{\mbox{Princeton University}}
\affil[15]{\mbox{New York University}}
\affil[16]{\mbox{Zhejiang University}}
\affil[17]{\mbox{University of North Carolina at Chapel Hill}}
\affil[18]{\mbox{Technical University of Darmstadt}}
\affil[19]{\mbox{University of Pennsylvania}}
\affil[20]{\mbox{Tsinghua University}}
\affil[21]{\mbox{Peking University}}
\affil[22]{\mbox{Stanford University}}
\affil[23]{\mbox{Carnegie Mellon University}}

\projectwebsite{\PaperWebsite}{\texttt{\PaperWebsite}}
\pdfauthor{%
  Chengyang Li, Bai Xu, Chi Su, Anqi Li, Haowen Sun, Kui Wu, Li Lin, Yiming Shi, Jinshan Ren,
  Fengrui Tian, Chenhao Li, Maximilian Schmitz, Zhiyang Dou, Zhen Wu, Zihan Wang, Shuangyu Xie,
  Kaiyuan Chen, Yuxin Chen, Thomas Tian, Boris Ivanovic, Yi Ru Wang, Kolento Hou,
  Yuxuan Kuang, Xiangtong Yao, Yi Xie, Jiahui Lei, Wentao Zhu, Yizhou Wang, Mingsheng Long, Yueqi Duan,
  Mingyu Ding, Alois Knoll, Jan Peters, Danica Kragic, Aude Billard, Robert Katzschmann, Dhruv Shah,
  Wojciech Matusik, Marco Pavone, Abhishek Gupta, Dieter Fox, Masayoshi Tomizuka,
  Ken Goldberg, Jitendra Malik, Zhaoshuo Li, C. Karen Liu, Jiajun Wu, Jianfei Yang, Shuran Song,
  Linxi “Jim” Fan, Ming-Yu Liu, Pieter Abbeel, Jialong Wu, Fangfu Liu, Jiangran Lyu%
}
\date{December 2026}
\teaserfigure[EmbodiVerse spans a broad spectrum of open-world embodiments and practical physical tasks.\label{fig:teaser}]{%
  \includegraphics[width=\linewidth]{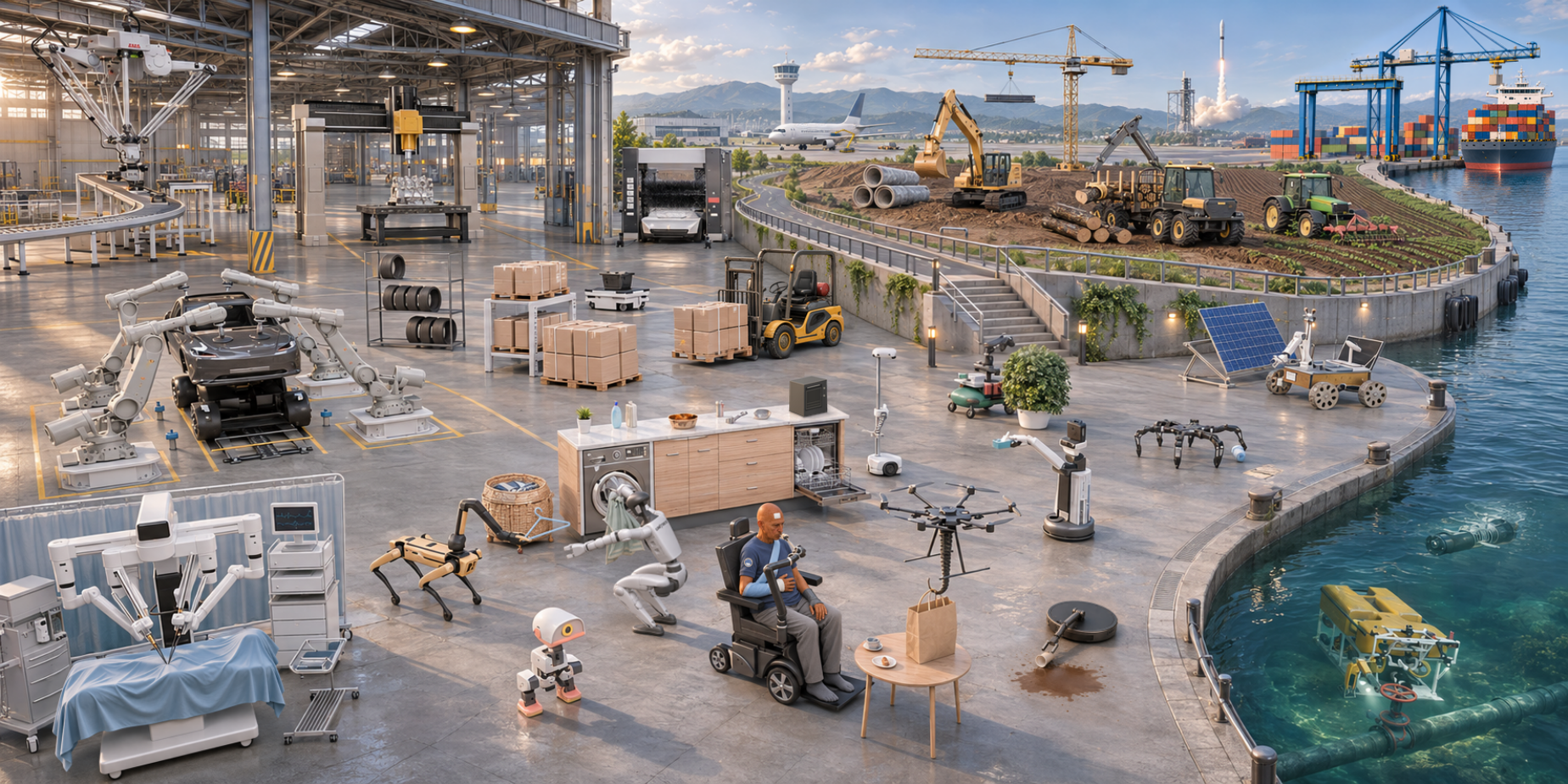}%
}

\begin{document}
\begin{abstract}
Existing benchmarks for physical AI remain concentrated on a narrow range of robotic platforms and activities, limiting their ability to assess
unfamiliar embodiment use in unexpected conditions. We introduce EmbodiVerse, the first large-scale benchmark focused on open-world embodiments and task scenarios. It comprises 1,000 tasks spanning 143 embodiments, derived from real-world scenarios and constructed through a comprehensive real-to-sim pipeline. 
Beyond ideal operating conditions, EmbodiVerse incorporates disruptions encountered in practical deployment, evaluating adaptation to missing configuration information, sensor faults, and actuator faults.
Extensive experiments reveal emerging embodiment awareness and online identification as frontier foundation models perform manipulation and locomotion across diverse morphologies.
Yet translating this understanding into reliable, safe action remains challenging for precise contact control and continuous dynamic stabilization.
By open-sourcing EmbodiVerse, we provide a shared platform for advancing physical AI in the open world.
\end{abstract}

\maketitle
\section{Introduction}
\label{sec:intro}

Frontier AI models~\cite{openai2026gpt6astra,anthropic2026opus55,deepseek2026v41flash,zai2026glm53flash,kimi2026k3} have recently demonstrated the ability to reason about and interact with the physical world~\cite{anthropic2026fable52,berman2026embody,galbot2026astra,wang2026thea,shen2026embodiedswe,wang2026embodiedfirstexam}. Advancing this emerging physical intelligence requires benchmarks that systematically assess how well these capabilities generalize. While existing benchmarks increasingly test generalization to unseen objects, scenes, and instructions~\cite{james2019rlbench,yu2019metaworld,mees2021calvin,liu2023libero,li2024behavior1k,nasiriany2024robocasa,li2024simpler,zhang2024vlabench,chen2026robodojo}, they primarily evaluate a limited range of robotic embodiments, such as tabletop arms, mobile manipulators, and humanoids~\cite{sferrazza2024humanoidbench,parakh2025anybody}.
Moreover, their evaluations largely assume ideal operating conditions, overlooking challenges encountered during practical deployment such as sensor faults~\cite{murphy1999sensingfailures}, actuator faults~\cite{sun2021rotorfailure,zhong2026ftwbc,jo2026jointfaults}, and other disruptions~\cite{zhou2026liberopro2}.

We argue that general physical intelligence~\cite{physicalintelligence2025pi05,openx2023,billard2025roadmap}  should generalize beyond typical laboratory settings to a wider range of real-world embodiments and physical tasks, from cranes operating on construction sites to robots performing underwater maintenance and surgery~\cite{yang2018grandchallenges,werfel2014termes,johns2023excavation,katzschmann2018softfish,dupont2021medical,saeidi2022surgery}.
It should also enable agents to detect and adapt to changes in their embodiments and use interaction feedback to operate reliably under imperfect conditions. However, our community still lacks a systematic benchmark to evaluate how well current models generalize and adapt in these settings and better understand their limitations.

To this end, we introduce \textbf{EmbodiVerse}~(\figref{fig:teaser}), the first large-scale realistic simulation benchmark that moves physical intelligence evaluation beyond laboratory robots to open-world embodiments, practical physical tasks, and deployment disruptions. The benchmark has three key features. \textbf{(I) Open-world Coverage.} EmbodiVerse comprises \textbf{1,000 tasks spanning 143 embodiments across five application domains}: engineering, transport, services, agriculture, and science. It captures the rich diversity of real-world physical intelligence in embodiment morphologies~\cite{pfeifer2007embodiment,sihite2023morphobot,gao2026detachable}, sensing and control mechanisms, physical interactions, and operating environments. \textbf{(II) Real-world Grounding.}
All tasks are derived from real-world scenarios, which we construct through a comprehensive real-to-sim pipeline integrating physics simulation~\cite{newton2025} and photorealistic rendering~\cite{nvidia2025isaacsim}. The resulting environments and tasks undergo rigorous validation of physical fidelity and task feasibility.
\textbf{(III) Disruption Testing.} We introduce \emph{embodiment disruptions} that limit access to embodiment model files, degrade sensor feedback, or alter command execution. These disruptions are applied individually or in pairs while keeping task goals fixed, enabling systematic evaluation of online adaptation.
To support evaluation across different settings, EmbodiVerse provides a unified interface~\cite{anthropic2024mcp} and sandbox with three control modes~\cite{wang2026embodiedfirstexam}.

Through extensive experiments on EmbodiVerse, we
systematically characterize
the physical capabilities and limitations of frontier foundation models. 
We evaluate foundation models on two subsets of EmbodiVerse under nominal conditions and assess how they identify and adapt to embodiment disruptions.
Success rates peak at \textbf{47.0\%} in the nominal evaluations and \textbf{35.7\%} in the disruption evaluation. In these evaluations, foundation models show emerging cross-embodiment competence yet remain far from reliable execution.
Closer analysis of model behavior yields three key findings:
\begin{itemize}

    \item \textbf{Frontier foundation models exhibit emerging general embodiment awareness and online identification capabilities.} They are capable of integrating multi-view observations, joint states, and force feedback to understand body-environment relations, and actively probing control mappings to calibrate approximate kinematic models. Such capabilities have not been systematically demonstrated in vision-language-action models (VLAs) or world action models (WAMs)~\cite{kim2024openvla,zhang2025navfom,li2026tango, lyu2025dywa,lyu2026lda1b,ye2026dreamzero}.

    \item \textbf{Frontier foundation models adapt manipulation and locomotion to diverse morphologies, but struggle with high-frequency stabilization.} They assign functional roles to fingers and control both hands with coupled actuation and soft robots~\cite{rus2015softrobots,laschi2016softrobotics}, yet struggle to sustain rapid attitude and balance corrections in aerial vehicles~\cite{floreano2015drones,loquercio2021flight,kaufmann2023droneracing} and humanoids~\cite{radosavovic2024humanoid}.

    \item \textbf{Frontier foundation models exhibit stronger capabilities in understanding and planning than in reliable and safe execution.} They recognize object affordances but often fail at precise geometric alignment and contact-rich manipulation~\cite{billard2019manipulation,johannsmeier2025tactile}, owing to inaccurate state estimation, poor action-consequence prediction, and limited physical safety awareness~\cite{iskandar2024touch}.
    
\end{itemize}

We envision future foundation models becoming increasingly capable of operating diverse physical systems. Realizing this vision requires more interaction data~\cite{lin2025datascaling} across diverse embodiments, tasks, and disruptions~\cite{laskey2017dart} to improve generalization, online adaptation, and control reliability. By open-sourcing EmbodiVerse, we provide a shared platform for AI researchers, roboticists, and domain experts to develop realistic tasks, evaluate emerging capabilities, and share insights from both successes and failures.

\begin{figure}[!t]
\centering
\includegraphics[width=\linewidth]{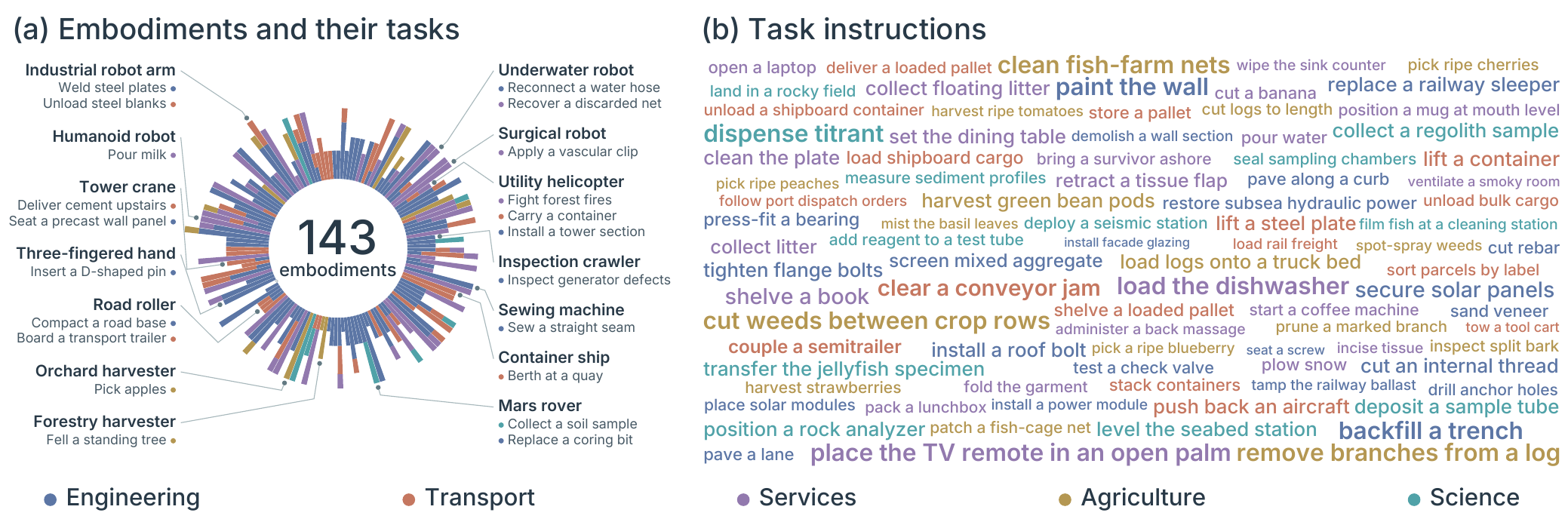}
\caption{\textbf{Open-world embodiments and diverse tasks.} (a) Open-world embodiments with their task examples colored by application domain. (b) Diverse tasks across operating scenarios.}
\label{fig:coverage}
\end{figure}

\section{Benchmark Design and Construction}
\label{sec:benchmark-design}

EmbodiVerse aims to evaluate the ability of foundation models to perform real-world tasks across diverse embodiments and domains. We construct and validate realistic simulation tasks with executable outcome criteria, and introduce embodiment disruptions to assess online adaptation.

\subsection{Design Principles}

The design of EmbodiVerse is guided by two principles. \textbf{(I) Diversity.} EmbodiVerse substantially broadens the scope of embodiments in physical intelligence. We incorporate embodiments from a wide range of industrial sectors, spanning diverse kinematic structures, dynamics, and modes of interaction with the environment~\cite{pfeifer2007embodiment,yang2018grandchallenges}. \textbf{(II) Realism.} All tasks in EmbodiVerse are constructed from real-world productive activities, with each set in a visually realistic scene that replicates the embodiment's operating environment. Beyond nominal operation, EmbodiVerse further introduces embodiment disruptions, including incomplete embodiment information, unreliable observations, and constrained execution, to reflect imperfect deployment conditions.

\begin{figure}[t]
\centering
\includegraphics[width=\linewidth]{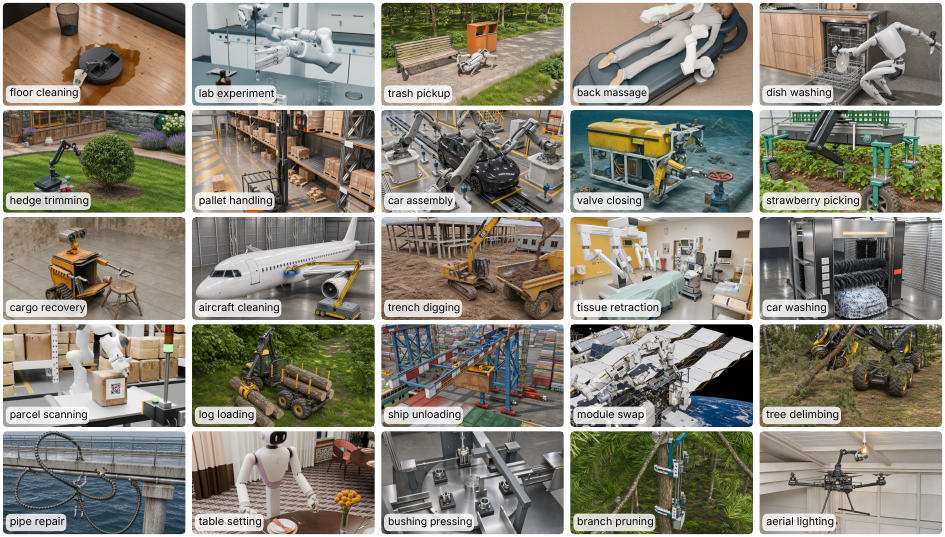}
\caption{\textbf{Task examples of EmbodiVerse.} Diverse embodiments and tasks in realistic simulated environments.}
\label{fig:gallery}
\end{figure}

\subsection{Embodiments and Tasks}
\label{sec:scope-taxonomy}
\label{sec:task-specification}

\paragraph{Embodiment and Task Coverage.}
EmbodiVerse comprises 143 embodiments and 1,000 tasks across engineering, transport, services, agriculture, and science (\figref{fig:coverage}). These embodiments include both individual machines and systems of multiple coordinated components, such as a wheelchair with an integrated robotic arm. Embodiments range from general-purpose research platforms to container cranes, crop harvesters~\cite{asseng2019agriculture}, surgical systems~\cite{dupont2021medical,saeidi2022surgery}, and orbital robots~\cite{gao2017space,gregg2024armadas}. \figref{fig:gallery} illustrates representative tasks in visually realistic simulated environments.

\paragraph{Task Definition.}
Each task specifies an embodiment, scene, interactive objects, and initial state, with a plain-language instruction defining the goal, constraints, and task-specific simulation-time limit without prescribing a solution. Each task provides observation and action interfaces suited to its embodiment and operational needs. Depending on the task, observations include camera images, joint-state feedback, and force feedback. Cameras provide onboard views with controllable orientations when supported by the embodiment, as well as external views in scenarios where external monitoring is realistic. Joint-state feedback provides joint positions and velocities, while task-specific force feedback may include wrist force readings or fingertip tactile signals. Actions control joint positions, wheel velocities, tool switches, or engine thrust. Each control channel has a generic identifier and specifies its function, control type, unit, and range. A task-specific evaluator applies success and failure criteria to internal simulation states, checking whether physical goals are achieved and operating constraints are respected. For example, object placement may require stable support after release, while massage imposes limits on contact forces. Please refer to Appendix~\ref{app:interface} for more details.

\subsection{Embodiment Disruptions}
\label{sec:disruptions}

\begin{figure}[t]
\centering
\includegraphics[width=\linewidth]{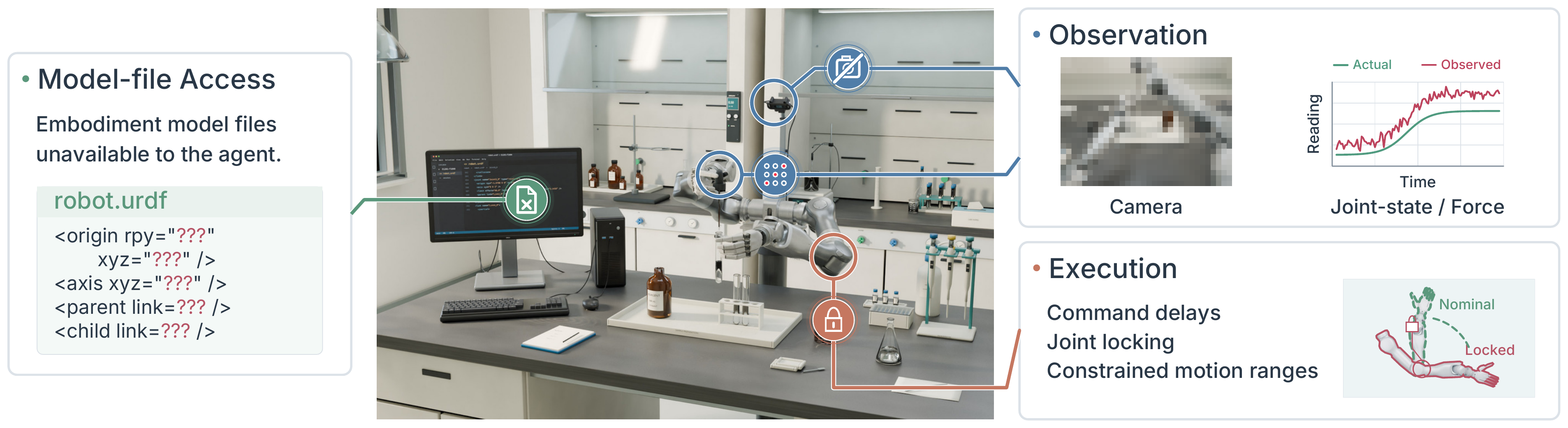}
\caption{\textbf{Embodiment disruptions.} Open-world operation may involve unavailable embodiment model files, observation errors, or execution errors.}
\label{fig:disruptions}
\end{figure}

To model the imperfections and faults of real-world machines in open-world operation, we introduce \emph{embodiment disruptions}. Prior work on robot damage recovery has similarly used action and sensor feedback to update a robot's self-model~\cite{bongard2006selfmodeling,kwiatkowski2019selfmodeling,chen2022selfmodeling,ledezma2023selfdiscovery}, or trials on damaged robots to select compensatory behaviors~\cite{cully2015adapt}. As shown in \figref{fig:disruptions}, our disruptions span three dimensions: model-file access (M), observation (O), and execution (E). M withholds the embodiment's model files, including its Unified Robot Description Format (URDF) file and associated meshes. O applies blur or masking to camera views, removes selected views, or alters joint-state or force readings through scaling, bias, or additive noise. E introduces command delays, locks joints, or restricts motion ranges.

We consider three evaluation conditions: nominal conditions without disruptions, single-dimension disruptions affecting one dimension, and combined disruptions affecting two dimensions. Disruption configurations remain fixed and hidden throughout each task attempt, requiring the agent to infer their effects through interaction. Across conditions, agents retain access to control descriptions and permitted feedback, while task goals and evaluation criteria remain unchanged (Appendix~\ref{app:fidelity}).

\subsection{Construction and Validation}
\label{sec:construction}

EmbodiVerse is constructed through an agentic pipeline covering asset preparation, scene construction, and task validation, with human review at key stages (Appendix~\ref{app:construction}).

\paragraph{Asset Preparation.}
We prepare physically plausible assets for embodiments, environments, and objects grounded in real-world references. Embodiments use official physical models where available; otherwise, geometry comes from CAD models or visual meshes, with image-based reconstruction as a fallback. We add missing articulation, collision geometry, mass and inertia properties, and actuator configurations, then check physical consistency (Appendix~\ref{app:curation}). Environment and object assets are adapted from 3D assets or built from real-world references. Reviewers check visual fidelity, scale, and physical plausibility.

\paragraph{Scene Construction.}
We construct task scenes using prepared assets, with objects and initial states configured for the intended operation. Scenes are simulated in Newton~\cite{newton2025} and rendered in NVIDIA Isaac Sim~\cite{nvidia2025isaacsim}. Core rigid-body contact, articulation, and deformable or granular interactions are handled by Newton's physics solvers, while phenomena such as liquid transfer, underwater buoyancy and drag, and varying gravity are modeled through calibrated particle proxies or task-specific physical approximations (Appendix~\ref{app:task-assembly}). Reviewers check object placement and support.

\paragraph{Task Validation.}
Task validation checks whether tasks are physically feasible and properly specified. Physical feasibility is validated through simulated execution. Human reviewers check instructions for clear goals and constraints, camera views for object and target identification, and evaluation criteria for alignment with task requirements. For disrupted variants, additional checks ensure that tasks remain solvable under disruptions.

\section{Evaluation Protocol}
\label{sec:evaluation-pipeline}

\begin{figure}[!t]
\centering
\includegraphics[width=\linewidth,trim=12bp 12bp 12bp 12bp,clip]{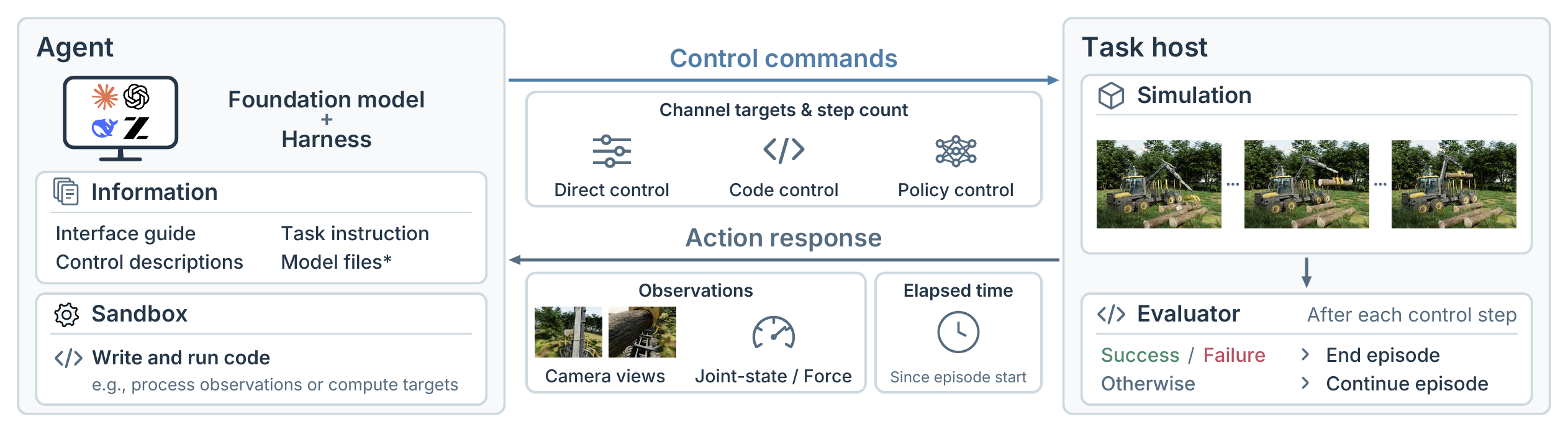}
\caption{\textbf{Evaluation protocol.} The agent sends commands through direct control, code, or trained policies and receives observations and elapsed time since episode start. The evaluator checks outcomes after each step. The asterisk (*) indicates that model files are not provided under disruptions involving model-file access (M).}
\label{fig:evaluation-pipeline}
\end{figure}

\begingroup
\setlength{\emergencystretch}{1em}
EmbodiVerse evaluates foundation-model agents through a common protocol for task execution and outcome assessment, as illustrated in \figref{fig:evaluation-pipeline}. Each episode is a single task attempt in which an agent operates one embodiment under an assigned evaluation condition (\secref{sec:disruptions}), enabling fair comparison across heterogeneous machines and models. We describe the closed-loop execution interface, supported control paradigms, episode termination criteria, and quantitative metrics below.
\par\endgroup

\subsection{Interaction Interface and Control}
\label{sec:agent-embodiment-interaction}
EmbodiVerse provides a common interaction interface through which agents can inspect an embodiment's available observations and controls and use feedback to guide task execution. The agent accesses observation and action interfaces and an isolated code sandbox via the Model Context Protocol (MCP).

Each episode starts with a task instruction and interface guide. Execution proceeds in control steps, each advancing simulation time by a fixed interval (Appendix~\ref{app:control}). An action specifies channel targets and the number of steps to execute; unspecified channels retain their targets. After the requested steps are executed, the agent receives updated observations and simulation time since episode start.

The interface supports the following control methods, individually or in combination: (1) direct control selects channel targets from observations; (2) code control involves writing and running controllers or planners in the sandbox; and (3) policy control involves training and deploying a learned control policy. The sandbox also enables agents to process observation images, compute forward and inverse kinematics, and plan action sequences.

\subsection{Termination Conditions and Metrics}
\label{sec:evaluation-protocol}
Each episode ends in either success or failure. After each control step, the evaluator checks the task-specific criteria (\secref{sec:task-specification}) to determine whether the episode should terminate. The episode ends in success when all required criteria are met. Failure occurs if a task-defined failure condition is triggered, the simulation-time limit expires, or the agent gives up with a stated reason.

Evaluation metrics capture task completion and resource consumption. Task completion is measured by success rate, with evaluation sets and conditions detailed in \secref{sec:experiments}. Resource consumption is measured by mean simulation time and API cost per episode, including both successful and failed episodes. See Appendix~\ref{app:resources} for details.

    \section{Experiments}
\label{sec:experiments}

\begingroup
% Allow large results figures at the top of text pages.
\renewcommand{\topfraction}{0.9}
\renewcommand{\textfraction}{0.08}
% Keep captions close to their figures and separate successive figure groups.
\captionsetup[figure]{skip=2.5pt}
\setlength{\textfloatsep}{10pt plus 1pt minus 1pt}
\newcommand{\ExperimentFigureGap}{\par\nointerlineskip\vspace{8pt}}

\begin{figure}[!t]
\centering
\includegraphics[width=\linewidth]{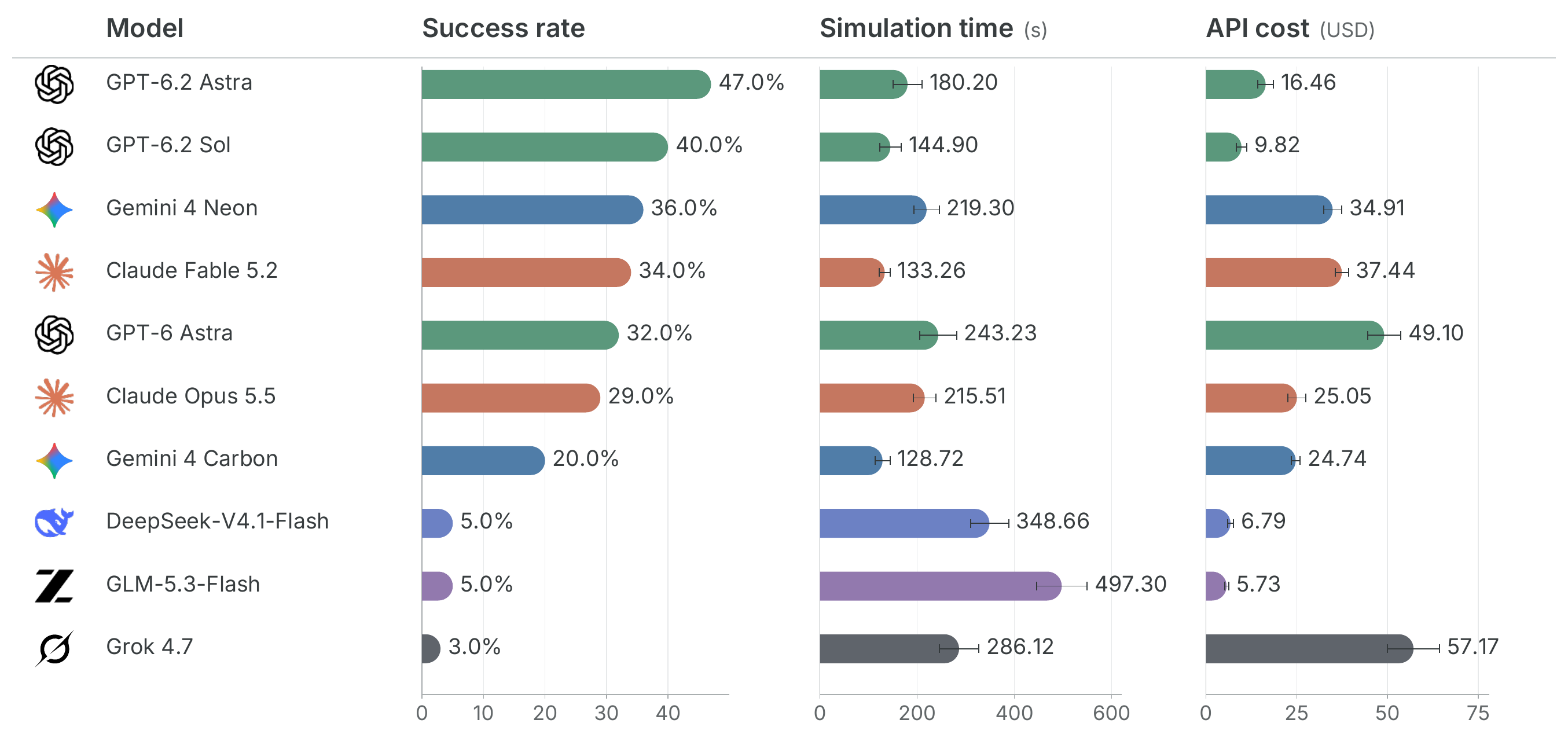}
\caption{\textbf{Performance and resource consumption on EmbodiVerse-100.} Success rates, mean simulation time, and mean API cost per episode across ten foundation models. Simulation time and API cost are averaged over successful and failed episodes. Their error bars show $\pm 1$ SEM.}
\label{fig:embodiverse-100}
\end{figure}

% Reserve the first experiment page for Figure 6.
\suppressfloats[t]

\begin{figure}[t]
\centering
\begin{minipage}{\linewidth}
\centering
\captionsetup{type=figure}
\includegraphics[width=\linewidth]{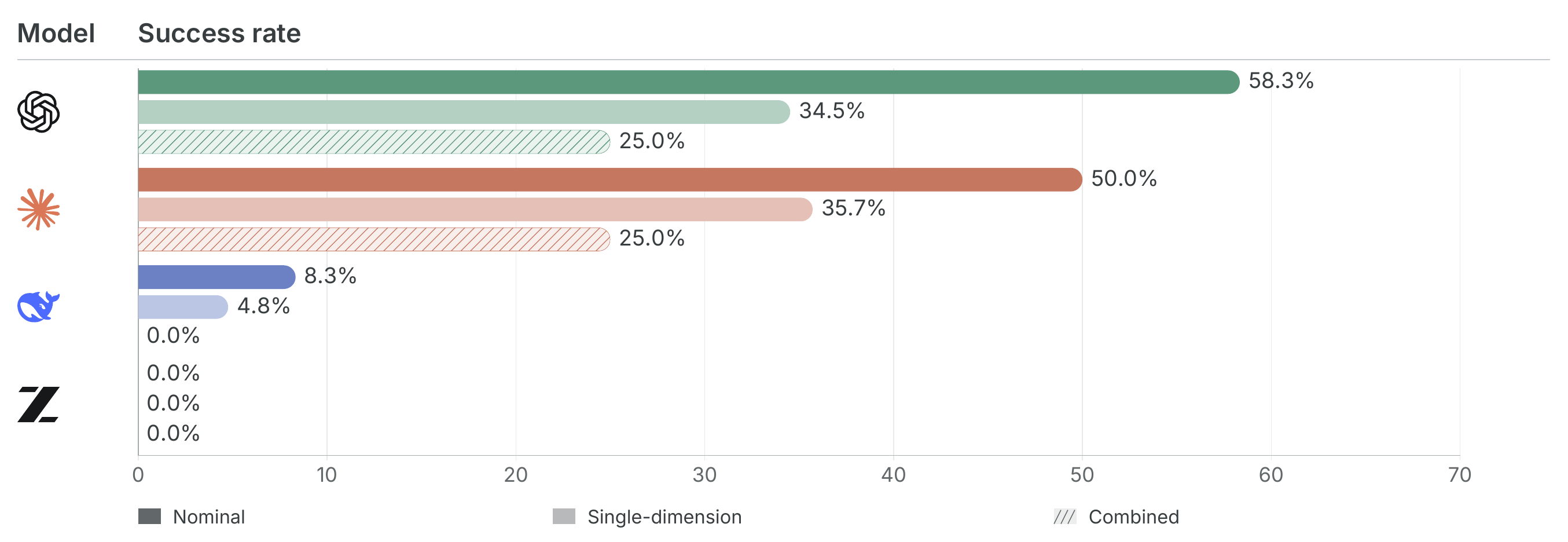}
\caption{\textbf{Success rates on EmbodiVerse-Disruptions.} Success rates for four foundation models across 12 tasks under single-dimension and combined disruptions, with nominal performance shown for reference.}
\label{fig:disruption-success}
\end{minipage}
\ExperimentFigureGap
\begin{minipage}{\linewidth}
\centering
\captionsetup{type=figure}
\resizebox{\linewidth}{!}{\includegraphics{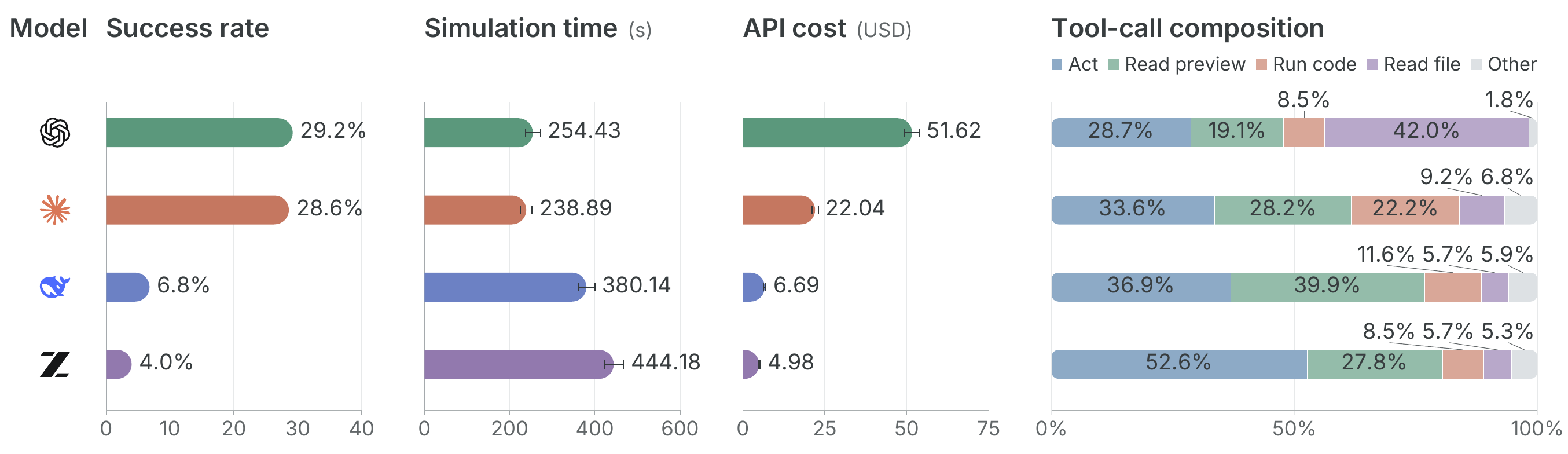}\space}
\caption{\textbf{Performance, resource consumption, and tool usage on EmbodiVerse-500.} Success rates, mean simulation time, mean API cost per episode, and tool-call composition across four foundation models. Resource consumption includes successful and failed episodes. Error bars show $\pm 1$ SEM for simulation time and API cost.}
\label{fig:main-results}
\label{fig:episode-resources}
\end{minipage}
\end{figure}

We evaluate foundation models under nominal conditions on EmbodiVerse-100 and EmbodiVerse-500, two subsets containing 100 and 500 tasks, respectively. We further evaluate models on EmbodiVerse-Disruptions, a 12-task subset with seven single-dimension disruption conditions and three combined disruption conditions per task, yielding 120 task--condition pairs per model. All tasks are manually selected to represent the benchmark's application domains and embodiment types, with the selection criteria detailed in Appendix~\ref{app:agents}.

Following the interaction protocol in \secref{sec:evaluation-pipeline}, we compare ten foundation models on EmbodiVerse-100: GPT-6.2 Astra, GPT-6.2 Sol, GPT-6 Astra, Claude Opus 5.5, Claude Fable 5.2, Gemini 4 Neon, Gemini 4 Carbon, Grok 4.7, DeepSeek-V4.1-Flash, and GLM-5.3-Flash. To examine performance across a broader range of tasks, we evaluate GPT-6 Astra, Claude Opus 5.5, DeepSeek-V4.1-Flash, and GLM-5.3-Flash on EmbodiVerse-500. These four models are also evaluated on EmbodiVerse-Disruptions. Appendix~\ref{app:agents} describes the agent harnesses and reasoning effort settings. Our detailed analyses of behavior, emerging capabilities, and execution bottlenecks focus on GPT-6 Astra and Claude Opus 5.5, using their trajectories under both nominal and disrupted conditions.

\subsection{Main Results}
\label{sec:main-results-outline}

\paragraph{Effectiveness Analysis.} On EmbodiVerse-100 (\figref{fig:embodiverse-100}), success rates vary substantially across the ten evaluated foundation models: GPT-6.2 Astra leads at 47.0\% and GPT-6.2 Sol reaches 40.0\%, outperforming Gemini 4 Neon (36.0\%), Claude Fable 5.2 (34.0\%), GPT-6 Astra (32.0\%), Claude Opus 5.5 (29.0\%), and Gemini 4 Carbon (20.0\%), whereas DeepSeek-V4.1-Flash and GLM-5.3-Flash both reach 5.0\%, and Grok 4.7 reaches 3.0\%. Even so, the strongest model completes fewer than half of the nominal tasks, leaving substantial room for improvement. On EmbodiVerse-500, as shown in \figref{fig:main-results}, the four evaluated foundation models exhibit pronounced performance differences and remain challenged by open-world physical tasks. Under nominal conditions, GPT-6 Astra and Claude Opus 5.5 achieve substantially higher success rates of 29.2\% and 28.6\%, respectively, compared with 6.8\% for DeepSeek-V4.1-Flash and 4.0\% for GLM-5.3-Flash. On EmbodiVerse-Disruptions (\figref{fig:disruption-success}), success rates fall relative to nominal conditions. GPT-6 Astra and Claude Opus 5.5 reach 34.5\% and 35.7\%, respectively, under single-dimension disruptions and 25.0\% each under combined disruptions.

\paragraph{Efficiency Analysis.} On EmbodiVerse-100 (\figref{fig:embodiverse-100}), GPT-6.2 Astra and GPT-6.2 Sol have mean simulation times of 180.20~s and 144.90~s and mean API costs of \$16.46 and \$9.82, respectively, while also achieving the highest success rates. Claude Fable 5.2 averages 133.26~s at \$37.44, whereas DeepSeek-V4.1-Flash (\$6.79) and GLM-5.3-Flash (\$5.73) incur the lowest API costs but accumulate the longest simulation times (348.66~s and 497.30~s). Gemini 4 Neon, Gemini 4 Carbon, and Grok 4.7 have mean simulation times of 219.30~s, 128.72~s, and 286.12~s and mean API costs of \$34.91, \$24.74, and \$57.17, respectively, with Carbon achieving the shortest mean simulation time. On EmbodiVerse-500, we compare resource efficiency and tool-call composition across foundation models in \figref{fig:episode-resources}. Mean simulation time accumulates over executed control steps. Among the foundation models evaluated on this task set, Claude Opus 5.5 achieves the shortest mean simulation time at 238.89~s per episode. By contrast, DeepSeek-V4.1-Flash and GLM-5.3-Flash incur substantially lower API costs than Claude Opus 5.5 and GPT-6 Astra. Furthermore, the relative proportions of action execution, image reading, and code execution calls vary noticeably across models, reflecting distinct behavioral patterns analyzed below.

\begin{figure}[t]
\centering
\noindent\begin{minipage}[t]{0.485\linewidth}
\vspace{0pt}
\centering
\includegraphics[width=\linewidth]{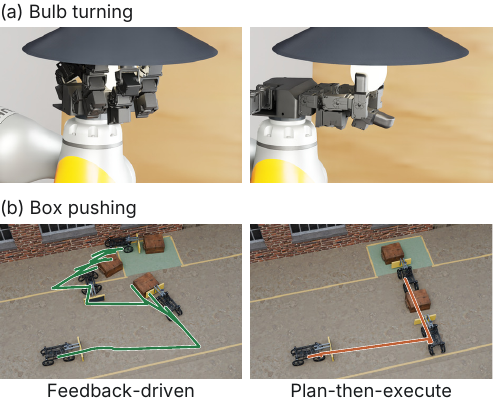}
\caption{\textbf{Comparison of behavioral patterns.} Feedback-driven vs.~plan-then-execute strategies on bulb turning and box pushing.}
\label{fig:interaction-strategies}
\end{minipage}\hfill
\begin{minipage}[t]{0.485\linewidth}
\vspace{0pt}
\centering
\includegraphics[width=\linewidth]{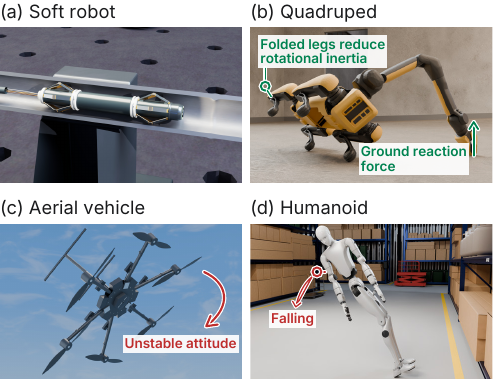}
\caption{\textbf{Qualitative analysis of locomotion.} The panels show a soft robot in a pipe, quadruped fall recovery, and instability in an aerial vehicle and a humanoid.}
\label{fig:locomotion-cases}
\end{minipage}
\end{figure}

\paragraph{Analysis of Behavioral Patterns.} Foundation models exhibit two behavioral patterns: feedback-driven strategies~\cite{huang2023innermonologue,castaman2021receding,shervedani2025vagueinstructions,silva2026mindgaps} and plan-then-execute strategies~\cite{lin2023text2motion,liang2022codepolicies,singh2023progprompt,ahn2022saycan}. The feedback-driven strategy relies on frequent, incremental action--observation cycles to update commands online from sensor feedback. The plan-then-execute strategy instead computes a structured trajectory or action sequence upfront, often via code-based planning, and executes it continuously with minimal intermediate replanning. Each strategy has distinct strengths and weaknesses depending on the task. For dexterous manipulation such as bulb turning in \figref[a]{fig:interaction-strategies}, the feedback-driven strategy produces more coordinated, human-like multi-finger behavior and completes the task faster, whereas the plan-then-execute strategy reduces the hand to a two-finger hook. Conversely, for long-horizon tasks such as box pushing in \figref[b]{fig:interaction-strategies}, the feedback-driven strategy introduces redundant corrective motions through repeated adjustments to deviations, while the plan-then-execute strategy aligns the platform first and transfers the box in one continuous pass.

\paragraph{Analysis of Locomotion.} Foundation models can control soft robots~\cite{rus2015softrobots,laschi2016softrobotics,hawkes2017vine} and execute fall recovery on quadrupeds~\cite{hwangbo2019legged,lee2020quadruped,miki2022perceptive}, but struggle to maintain dynamic balance on aerial vehicles~\cite{floreano2015drones,loquercio2021flight,kaufmann2023droneracing} and humanoids~\cite{radosavovic2024humanoid}. For the soft robot in \figref[a]{fig:locomotion-cases}, the agent drives the robot through the pipe by sequencing three independent voltage control channels to release the front anchor, elongate the body, and release the rear anchor. On the quadruped in \figref[b]{fig:locomotion-cases}, the agent recovers from a fall by tucking its legs to reduce rotational inertia and using ground reaction forces through its manipulator arm. By contrast, performance drops sharply on embodiments that require continuous dynamic stabilization. For the aerial vehicle in \figref[c]{fig:locomotion-cases}, maintaining flight requires high-frequency attitude adjustments. Failure to sustain these rapid corrections causes the vehicle to lose attitude stability. Similarly, the humanoid in \figref[d]{fig:locomotion-cases} has a more complex structure with an elevated center of mass over a narrow support polygon. Upper-body motions disrupt whole-body balance and cause the humanoid to fall.

\begin{figure}[t]
\centering
\includegraphics[width=\linewidth]{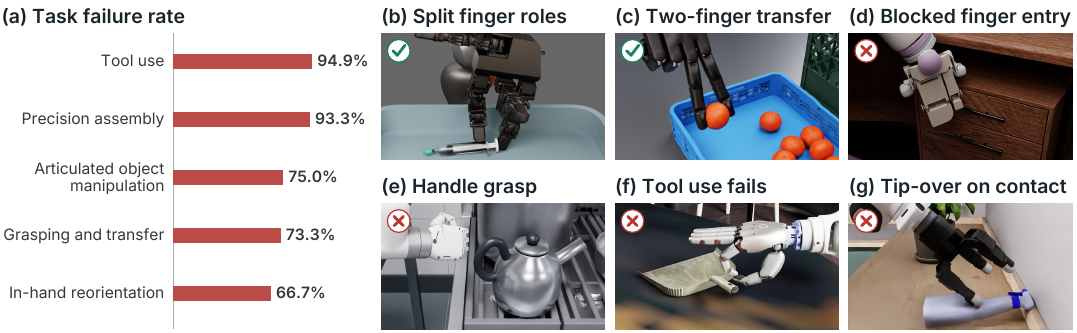}
\caption{\textbf{Experimental analysis of dexterous manipulation.} Cases span high- and low-DoF dexterous hands, direct-drive and tendon-driven actuation, three-, four-, and five-fingered designs, and the UMI hand.}
\label{fig:dexterity-overview}
\end{figure}

\paragraph{Analysis of Dexterous Manipulation.} In dexterous manipulation~\cite{billard2019manipulation,chen2023visualdexterity,johannsmeier2025tactile}, foundation models exhibit affordance and embodiment awareness and can directly control hands with diverse actuation mechanisms, yet still fall short of reliable physical execution in complex tasks. As shown in \figref[a]{fig:dexterity-overview}, failure rates are highest in tool use and precision assembly. On simpler tasks, models show functional awareness across hand morphologies. For syringe pressing with a four-fingered hand in \figref[b]{fig:dexterity-overview}, the agent assigns distinct fingers to stabilize the barrel and press the plunger. For orange grasping in \figref[c]{fig:dexterity-overview}, it directly controls a five-fingered tendon-driven hand despite its coupled actuation and operates it as a two-finger gripper. By contrast, complex operations expose execution failures. For drawer opening in \figref[d]{fig:dexterity-overview}, the agent fails to fold the thicker fingers of the UMI hand to insert the slender finger into the handle. Similarly, the agent targets the appropriate affordances yet fails to generate physically feasible grasp poses across tool-use tasks, including water pouring with a low-DoF hand in \figref[e]{fig:dexterity-overview}, dustpan pickup with a high-DoF hand in \figref[f]{fig:dexterity-overview}, and plant watering with a three-fingered hand in \figref[g]{fig:dexterity-overview}. These cases indicate that translating affordance and functional reasoning into precise 3D geometric and kinematic execution remains a central challenge.

\subsection{Emerging General Physical Intelligence in Foundation Models}
\label{sec:general-physical-agency}
\suppressfloats[t]

Frontier foundation models exhibit three emerging capabilities: embodiment identification and adaptation, embodiment awareness from observation, and embodied reasoning and planning. A single model can control diverse open-world embodiments to accomplish a wide range of physical tasks. By contrast, representative VLAs and WAMs~\mbox{\cite{kim2024openvla,physicalintelligence2025pi05,zhang2025navfom,li2026tango,lyu2025dywa,lyu2026lda1b,ye2026dreamzero}} have yet to demonstrate such zero-shot cross-embodiment capabilities (Appendix~\ref{app:vla-wam}).

\begin{figure}[t]
\centering
\includegraphics[width=\linewidth]{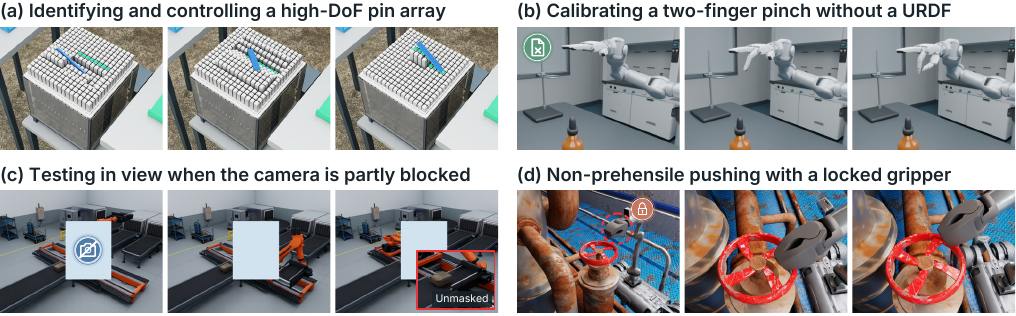}
\caption{\textbf{Embodiment identification and adaptation.} Agents probe how embodiments respond and use feedback to adapt their actions, including under embodiment disruptions.}
\label{fig:embodiment-adaptation}
\end{figure}

\paragraph{Embodiment Identification and Adaptation.}\label{sec:active-embodiment-identification}
Foundation models exhibit active probing for embodiment identification and adaptation to disruptions. When encountering an unfamiliar high-DoF embodiment such as ArrayBot~\cite{xue2024arraybot} in \figref[a]{fig:embodiment-adaptation}, the agent first performs single-channel probing to verify how commands map to pin positions and then actuates groups of pins to align the bar with the target row. Similar exploratory behavior enables agents to adapt under embodiment disruptions. In a titration task with the URDF withheld in \figref[b]{fig:embodiment-adaptation}, the agent calibrates approximate hand kinematics through index-finger flexion and thumb--index pinch tests before reaching for the dropper. When camera observations are partially occluded during suitcase transfer in \figref[c]{fig:embodiment-adaptation}, it tests tray motion in a visible region before returning to the masked handoff area. Even under actuator faults, such as a locked gripper during valve turning in \figref[d]{fig:embodiment-adaptation}, the agent uses joint tracking errors as proxies for contact force to rotate the handwheel through non-prehensile pushing (see Appendix~\ref{app:perturbation-robustness} for further examples).

\paragraph{Embodiment Awareness from Observation.}\label{sec:perception-and-exploration}
Foundation models develop embodiment awareness by fusing multimodal observations, including camera images, joint states, and force feedback, to relate their bodies and actions to the physical environment. Through active vision~\cite{bajcsy1988active}, agents deliberately reposition their cameras to resolve spatial uncertainty. In snake-robot navigation in \figref[a]{fig:interactive-perception}, the agent turns its head-mounted camera to estimate a pole's bearing and distance before re-observing after advancing. In carton manipulation in \figref[b]{fig:interactive-perception}, it raises the wrist camera after a push to inspect the carton's orientation and select an offset push toward a fixed scanner. Across low-overlap surround views in \figref[c]{fig:interactive-perception}, the agent uses neighboring vehicles as spatial landmarks to localize the same parking bay from the left view into the rear view. When visual cues alone show no apparent change, agents fuse camera observations with joint-state and force feedback to infer physical state. During bearing press fitting in \figref[d]{fig:interactive-perception}, downward pressing produces no visible change in the camera view while axial load rises to 226~N and ram stroke stalls; combining these multimodal signals, the agent infers that the bearing is likely seated and retracts the ram, verifying that it remains seated once the load drops to 0~N. Beyond viewpoint selection and multimodal fusion, agents can calibrate diverse cameras through controlled motion to locate external objects, for example by fitting a fisheye projection model to wrist-camera images.

\begin{figure}[t]
\centering
\includegraphics[width=\linewidth]{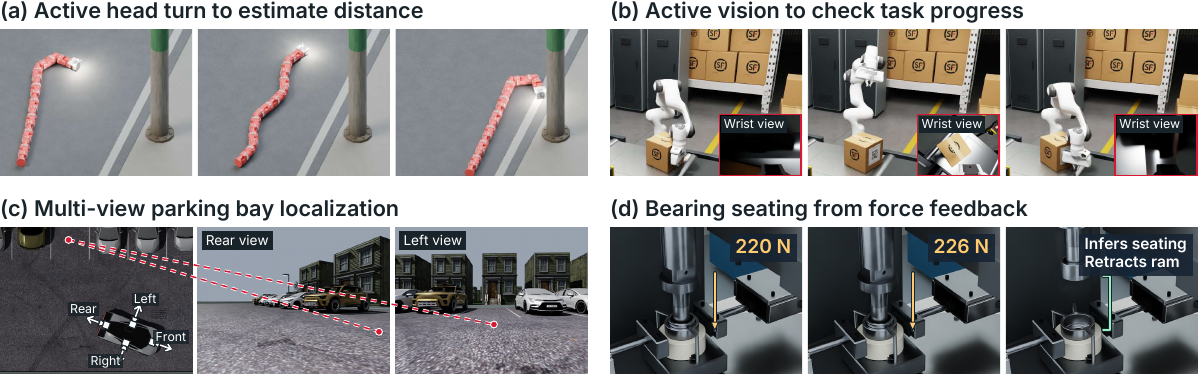}
\caption{\textbf{Embodiment awareness from observation.} Foundation models leverage diverse observation signals to acquire embodiment and task states across views and modalities.}
\label{fig:interactive-perception}
\end{figure}

\paragraph{Embodied Reasoning and Planning.}\label{sec:general-embodiment-planning}
Foundation models can directly control diverse open-world embodiments and perform complex multi-step inference to accomplish specialized tasks across domains. In concrete pouring with a crane in \figref[a]{fig:rollout-cases}, the agent must dispense a fixed mass of concrete into four target locations without direct measurements of either the discharged mass or the remaining hopper load. Instead, it infers the released mass from subtle upward shifts in hopper height and closes the gate early to account for concrete still falling. In tree cutting with a forestry harvester in \figref[b]{fig:rollout-cases}, the agent must clamp and saw through a standing trunk and verify separation before moving it. Without a dedicated cut-completion sensor, the agent performs a test lift and detects an increase in downward end-effector load from 2.22 to 2.55~kN to confirm that the severed trunk is fully supported before proceeding. Similarly, in plastic-bottle collection with a debris-collecting boat in \figref[c]{fig:rollout-cases}, the agent must gather floating bottles using an inclined intake conveyor. When a bottle jams at the intake, the agent recognizes the obstruction, clears it by reversing the conveyor belt, and resumes collection.

\begin{figure}[t]
\centering
\includegraphics[width=\linewidth]{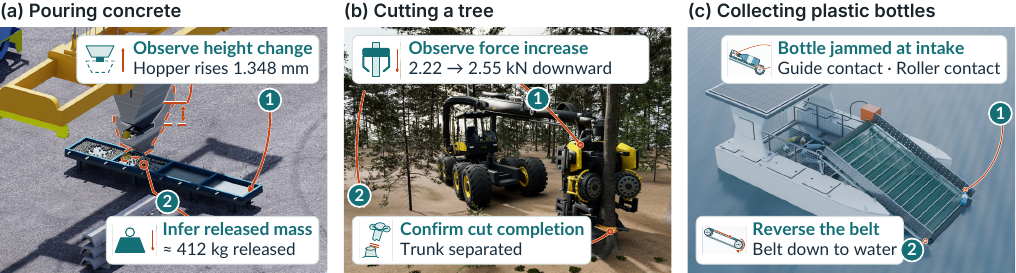}
\caption{\textbf{Cross-embodiment planning and execution.} Agents reason over physical observations to infer task states and execute actions across diverse embodiments.}
\label{fig:rollout-cases}
\end{figure}

\subsection{Bottlenecks in Reliable Execution}
\label{sec:reliable-physical-execution}
\suppressfloats[t]

Foundation models still exhibit a substantial gap in physical execution, driven by three primary deficits: imprecise physical state estimation, inaccurate action-consequence prediction, and insufficient physical safety. As shown in \figref{fig:embodiment-analysis}, execution failures remain pervasive across all skill categories, particularly in deformable manipulation, assembly, and tool use. Failure attribution in \figref{fig:failure-attribution} identifies four primary physical causes.

\begin{figure}[t]
\centering
\includegraphics[width=\linewidth]{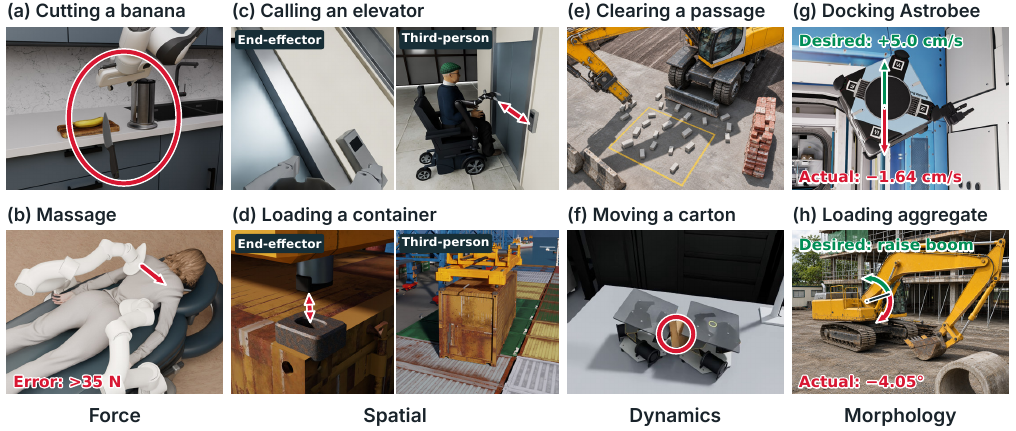}
\caption{\textbf{Qualitative analysis of failure cases.} Failures span force control, spatial perception, object dynamics, and embodiment morphology.}
\label{fig:physical-grounding-cases}
\ExperimentFigureGap
\noindent\begin{minipage}[t]{0.485\linewidth}
\vspace{0pt}
\centering
\includegraphics[width=\linewidth]{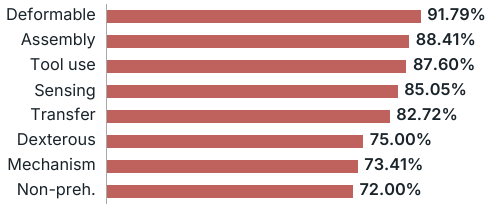}
\caption{\textbf{Failure by skill category.} Bars show the share of scored episodes that failed.}
\label{fig:embodiment-analysis}
\end{minipage}\hfill
\begin{minipage}[t]{0.485\linewidth}
\vspace{0pt}
\centering
\includegraphics[width=\linewidth]{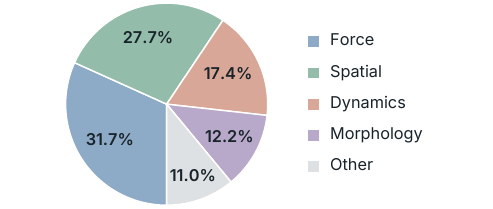}
\caption{\textbf{Failure attribution.} Slices show the share of failed episodes attributed to each cause.}
\label{fig:failure-attribution}
\end{minipage}
\end{figure}

\paragraph{Imprecise Physical State Estimation.}\label{sec:imprecise-physical-state-estimation}
Foundation models frequently misestimate physical states, including fine-grained spatial relations, contact conditions, and embodiment kinematics. In spatial estimation, inaccurate depth and coarse positioning hinder precise alignment. In the elevator task in \figref[c]{fig:physical-grounding-cases}, a wheelchair-mounted arm stops short of the wall panel due to inaccurate depth estimation, preventing the fingertip from depressing the call button; meanwhile, the agent misreads the close visual alignment as successful contact and fails to recognize that the button was not activated. In container loading in \figref[d]{fig:physical-grounding-cases}, although the agent localizes the container accurately from the third-person view, it fails to align the crane spreader within the tight tolerance required for peg-in-hole engagement of the twistlocks into the corner castings, leaving the locks unseated and lifting an empty spreader. Similar errors arise in embodiment kinematics and control-direction mapping: during Astrobee docking in \figref[g]{fig:physical-grounding-cases}, misinterpreting the body-frame velocity direction causes the vehicle to drift downward at $-1.64~\mathrm{cm/s}$ despite a desired upward ascent of $+5.0~\mathrm{cm/s}$, while in aggregate loading in \figref[h]{fig:physical-grounding-cases}, an inverted joint-direction assumption causes an attempted boom raise to instead lower the excavator boom by $4.05^\circ$.

\paragraph{Inaccurate Action-Consequence Awareness.}\label{sec:inaccurate-action-consequence-prediction}
Foundation models frequently fail to anticipate the\linebreak physical consequences of their actions, particularly in dynamic and contact-rich interactions. In passage clearing in \figref[e]{fig:physical-grounding-cases}, a wheeled excavator must push a stack of bricks out of a marked zone with its blade; rather than applying gentle, controlled pushes that keep the pile compact, the agent advances at excessive speed, imparting momentum that topples the stack and scatters blocks across the passage. In carton transfer in \figref[f]{fig:physical-grounding-cases}, moving the carton from the left tilting platform onto the right requires anticipating how platform inclination accelerates the object across the gap; without modeling sliding inertia and timing, the carton tips and drops into the gap between the platforms. This limitation becomes even more pronounced in dexterous manipulation in \figref{fig:dexterity-overview}, where oblique or asymmetric finger contacts with tools, handles, and containers induce unintended slip, rotation, or ejection that agents fail to anticipate before committing to an action.

\paragraph{Insufficient Physical Safety.}\label{sec:limited-execution-safety-and-recovery}
Foundation models remain limited in reactive recovery under physical disturbances, often leading to unsafe behaviors. When contact conditions shift abruptly, coarse closed-loop control prevents timely adjustment: in banana cutting in \figref[a]{fig:physical-grounding-cases}, changing blade loads and cutting torques destabilize the gripper's hold as the arm presses downward, causing the knife to slip and fall blade-down onto the counter before the agent corrects its grasp. Failing to react promptly to execution feedback also compromises physical human--robot safety~\cite{iskandar2024touch}, as in contact-rich massage in \figref[b]{fig:physical-grounding-cases}, where the dual-arm robot continues executing its prior downward plan after contact conditions shift along the body surface, driving force errors beyond $35~\mathrm{N}$ and exceeding safety limits. Similarly, on dynamically unstable embodiments such as aerial vehicles and humanoids in \figref{fig:locomotion-cases}, attitude and balance perturbations grow rapidly once triggered, and insufficient closed-loop stabilization prevents timely recovery, leading to unrecoverable crashes or falls.
\par
\endgroup

\section{Discussion}
\label{sec:discussion}

EmbodiVerse quantifies both the capabilities and limitations of foundation models in operating diverse embodiments across open-world tasks. While current models already demonstrate emerging embodiment awareness and cross-embodiment reasoning, future models will need stronger capabilities for reliable and safe execution, particularly in contact-rich manipulation and continuous dynamic stabilization. Although current success rates remain low, the rapid pace of model development suggests that benchmark performance may improve fast; nevertheless, a substantial gap persists between benchmark success and real-world deployment~\cite{billard2025roadmap}. Looking ahead, extending evaluation beyond single-agent settings to multiple agents collaboratively controlling distinct embodiments, alongside continued advances in foundation models, will bring us one step closer to general physical intelligence.

Beyond the present evaluation, EmbodiVerse could also serve as a shared platform for training control policies through reinforcement learning and comparing agent harnesses built around the same foundation model. These directions would enable researchers to build on EmbodiVerse without training foundation models from scratch.

\section{Limitations}
\label{app:limitations}

Despite its broad coverage of embodiments and physical tasks, EmbodiVerse still has three main limitations: \textbf{(I) Synchronous inference and execution.} Because foundation models incur substantial inference latency, the simulation pauses during inference and advances only after an action is generated. We expect this limitation to be alleviated as inference efficiency improves or through smaller, faster models. \textbf{(II) Real-to-sim physical fidelity.} Existing real-to-sim methods often fail to faithfully capture real-world physics in simulation~\cite{blancomulero2024cloth, wang2026contact, wang2026counterfactual, collins2021simulators, zhao2020sim2real, dou2026s4r, dou2026rigidformer, dou2026neuralactuator}. In EmbodiVerse, certain complex interactions rely on heuristic approximations that deviate from real-world physics. \textbf{(III) Sim-to-real validation.} EmbodiVerse is currently evaluated exclusively in simulation without real-world experiments due to the limited accessibility and safety constraints of diverse specialized embodiments. In the next stage, we plan to collaborate with academic and industry partners to validate sim-to-real transfer on physical platforms.

\section{Related Work}
\label{sec:related}

\paragraph{Benchmark for Foundation Models and Agents.}
Knowledge and reasoning benchmarks~\cite{hendrycks2021mmlu,wang2024mmlupro} assess multimodal understanding~\cite{liu2024mmbench,yue2024mmmu,yue2025mmmupro}, expert knowledge~\cite{rein2023gpqa,cais2026hle,malaviya2024expertqa}, and mathematical reasoning~\cite{hendrycks2021math,glazer2024frontiermath,luong2025imobench}. Software engineering~\cite{jimenez2023swebench,deng2026swebenchpro} and computer-use benchmarks~\cite{xie2024osworld,aggarwal2026gymanything,yuan2026osworld2} evaluate whether agents can carry out instructions with verifiable outcomes in digital environments~\cite{sun2026agentslastexam}. Physical and spatial reasoning benchmarks assess what models infer about properties~\cite{chow2025physbench,puyin2026quantiphy} and spatial relations from observations~\cite{fu2024blink,yang2025vsibench,wang2026mindcube}, and interactive evaluations let agents gather evidence by moving through a scene~\cite{hong2026esibench,cheng2025embodiedeval} or manipulating objects~\cite{yang2025embodiedbench}. EmbodiVerse asks whether an agent can use observations to select and revise actions until an operational goal is met.

\paragraph{Benchmarks for Robot Control.}
Manipulation suites~\cite{james2019rlbench,yu2019metaworld,mees2021calvin,liu2023libero,lyu2026codeactionbench,zhou2026liberopro2} test transfer across objects and goals~\cite{gu2023maniskill2,zhang2024vlabench,chen2026robodojo}, typically with a fixed robot arm. Household benchmarks~\cite{li2024behavior1k,nasiriany2024robocasa,nasiriany2026robocasa365} extend coverage to everyday scenes and activities~\cite{chen2026embodiedplayground}. Recent work~\cite{shen2026embodiedswe,berman2026embody,lu2026aspire,xiao2026enpire,chen2026mrbench} broadens the range of robots~\cite{sharma2026roboarcade,wang2026embodiedfirstexam,mu2025robotwin,parakh2025anybody} and control interfaces available to agents~\cite{liang2022codepolicies,huang2023voxposer,fu2026capx,zhou2026worldleague}. EmbodiVerse extends this direction by pairing 143 embodiment configurations with tasks grounded in their operational roles and testing selected tasks under model-file, observation, and execution disruptions.

\paragraph{Cross-Embodiment Policy Learning.}
Recent VLAs~\cite{black2024pi0,physicalintelligence2025pi05,zheng2026xvla,physicalintelligence2026pi07,li2026gazevla} and WAMs~\cite{ye2026dreamzero} demonstrate that a single model can support control across robot embodiments. Cross-embodiment generalization has also been evaluated in manipulation~\cite{xu2026ucagp,liu2026rdt2,sun2026asymeef}, legged locomotion~\cite{gupta2022metamorph,bohlinger2025urma}, and navigation~\cite{shah2023gnm,zhang2025navfom}. EmbodiVerse evaluates whether a single foundation-model agent can use the control interfaces and feedback of unfamiliar embodiments to perform tasks grounded in their intended functions.

\section{Conclusion}
\label{sec:conclusion}

We introduce EmbodiVerse, a benchmark encompassing 143 open-world embodiments and 1,000 diverse tasks, all grounded in realistic operating scenarios and verified for feasibility. EmbodiVerse covers nominal operating conditions as well as embodiment disruptions, enabling assessment of online adaptation to unavailable embodiment model files, sensor faults, and actuator faults. Evaluations on EmbodiVerse reveal emerging general physical intelligence in frontier foundation models, yet reliable execution still requires more accurate physical state estimation, sharper action-consequence prediction, and stronger physical safety through timely closed-loop recovery. Overall, EmbodiVerse establishes a rigorous, unified foundation for advancing general physical intelligence in the open world.

\printbibliography

\clearpage
\appendix
\section*{Appendix}
\section{Benchmark scope, construction, and validation}
\label{app:construction}

\subsection{Embodiment scope}
\label{app:inventory}
EmbodiVerse comprises 143 embodiments. These include individual machines and coordinated multi-component systems, such as an aerial platform with a robotic arm or a drill-pipe handling system where one machine holds the pipe and another tightens the connection. Their tasks span five application domains: engineering, transport, services, agriculture, and science\mainorsupplement{ (\figref{fig:coverage})}{}. \tabref{tab:catalog} lists the embodiments, brief descriptions and example tasks.

\begingroup
\footnotesize
\setlength{\tabcolsep}{4pt}
\renewcommand{\arraystretch}{1.05}
\begin{longtable}{@{}L{0.245\linewidth}L{0.375\linewidth}L{0.34\linewidth}@{}}
\caption{\textbf{Embodiments in EmbodiVerse.} Brief descriptions and example tasks.}\label{tab:catalog}\\
\toprule
\textbf{Embodiment} & \textbf{Description} & \textbf{Example tasks}\\
\midrule\endfirsthead
\caption[]{\textbf{Embodiments in EmbodiVerse (continued).}}\\
\toprule
\textbf{Embodiment} & \textbf{Description} & \textbf{Example tasks}\\
\midrule\endhead
\bottomrule\endfoot
Franka\allowbreak{}Panda~\cite{frankarobotics_ros} & Fixed robotic arm with a parallel gripper for tabletop manipulation. & Cut banana; Set table\\[3pt]
Franka\allowbreak{}Panda\allowbreak{}Cobot\allowbreak{}Pump~\cite{frankarobotics_ros,frankarobotics_description} & Fixed robotic arm with a vacuum end effector for retrieving objects from shelves. & Retrieve shelf product\\[3pt]
Marvin\allowbreak{}Sharpa~\cite{marvin_description,sharpa_models} & Fixed dual-arm robot with dexterous hands for coordinated manipulation. & Dose titrant; Sweep glass fragments\\[3pt]
UR5e\allowbreak{}Shadow\allowbreak{}Hand~\cite{mujoco_menagerie,shadow_robot_models} & Robotic arm with a Shadow dexterous hand for grasping and manipulating everyday objects. & Sort orange; Retrieve bandage from case\\[3pt]
X\allowbreak{}Arm7\allowbreak{}Aero\allowbreak{}Hand~\cite{wang2026aerohand} & Robotic arm with a tendon-driven hand for handling books, capsules and other objects. & Shelve book; Load coffee capsule\\[3pt]
KUKA\allowbreak{}Iiwa7\allowbreak{}LEAP\allowbreak{}Hand~\cite{shaw2023leaphand} & Robotic arm with a LEAP dexterous hand for grasping and turning objects. & Tighten light bulb\\[3pt]
Franka\allowbreak{}Panda\allowbreak{}Allegro\allowbreak{}V5~\cite{allegro_v5_3f} & Robotic arm with a three-finger Allegro hand for object handling and tool use. & Load microwave; Spray plant leaves\\[3pt]
Sphinx\allowbreak{}Hand~\cite{patel2025sphinx} & Fixed three-finger spherical parallel hand for holding and reorienting objects around a near-fixed center. & Insert D-shaped peg; Scan two cube faces\\[3pt]
Roller\allowbreak{}Grasper\allowbreak{}V2~\cite{yuan2020rollergrasper} & Three-finger grasper with driven rollers for feeding and rotating objects within the grasp. & Feed cylinder axially; Scan block faces\\[3pt]
X\allowbreak{}Arm7\allowbreak{}HASHI~\cite{allison2024hashi} & Robotic arm with actuated chopsticks for handling small parts. & Sort small parts\\[3pt]
Tri\allowbreak{}Finger\allowbreak{}Edu~\cite{wuthrich2021trifinger} & Tabletop platform with three articulated fingers for positioning and reorienting objects. & Position puck; Reorient cube\\[3pt]
Franka\allowbreak{}Panda\allowbreak{}Spi\allowbreak{}Robs~\cite{wang2025spirobs} & Robotic arm carrying a flexible tentacle for reaching and grasping in confined spaces. & Extract sleeve\\[3pt]
Rainbow\allowbreak{}RBY1\allowbreak{}A~\cite{rainbow_rby1_sdk} & Wheeled robot with two arms and a movable torso for mobile manipulation. & Restock drinks; Load dishwasher\\[3pt]
ARXA\allowbreak{}Cone~\cite{arx_robot_models} & Mobile dual-arm robot with grippers and a lifting torso for household and assembly tasks. & Fold garment; Install memory and graphics card\\[3pt]
Dual\allowbreak{}Arm\allowbreak{}Mobile\allowbreak{}Manipulator & Wheeled robot with two arms, articulated hands and a lifting torso for mobile object handling. & Set table for two; Pack groceries\\[3pt]
Hello\allowbreak{}Robot\allowbreak{}Stretch4~\cite{hello_stretch4} & Mobile robot with a telescoping arm for reaching shelves and furniture. & Deliver remote to bedside tray\\[3pt]
Unitree\allowbreak{}B1\allowbreak{}Z1~\cite{unitree_ros_models} & Quadruped carrying a manipulator for inspection and object handling. & Collect litter; Open inspection cabinet\\[3pt]
Spot\allowbreak{}Arm~\cite{mujoco_menagerie} & Quadruped with an onboard arm and gripper for inspection and manipulation. & Position inspection probe\\[3pt]
Microduck~\cite{pollen_microduck} & Small biped with an actuated lower jaw for walking, kicking and carrying objects. & Kick ball into goal; Place pencil on target\\[3pt]
Phantom\allowbreak{}X\allowbreak{}Hexapod~\cite{humarobotics_phantomx} & Six-legged walking robot for traversing uneven ground and inspection routes. & Cross drainage channel\\[3pt]
Unitree\allowbreak{}G1\allowbreak{}Dex3~\cite{unitree_ros_models} & Humanoid with dexterous hands for household manipulation. & Load dishwasher; Pack lunchbox\\[3pt]
Unitree\allowbreak{}H2\allowbreak{}Inspire~\cite{unitree_ros_models,unitree_xr_models} & Humanoid with Inspire dexterous hands for carrying and placing objects. & Place instrument tray\\[3pt]
Arc\allowbreak{}Delta~\cite{arc_delta_model,mujoco_menagerie} & Parallel-arm robot for sorting parts and packages on production lines. & Sort parts by color; Sort conveyor packages\\[3pt]
Drill\allowbreak{}Pipe\allowbreak{}Handling\allowbreak{}System & Two machines for drill-pipe connections: a pipe handler holds and positions the pipe while an iron roughneck tightens or loosens the joint. & Make up pup joint connection\\[3pt]
ABBIRB6700 & Industrial robotic arm with interchangeable tools for welding, fastening and load handling. & Weld steel plates; Weld beam column joint\\[3pt]
Juki\allowbreak{}AMS221\allowbreak{}F~\cite{juki_ams221f} & Sewing machine that moves clamped fabric beneath a stitching head. & Sew straight seam; Sew circular patch\\[3pt]
Staubli\allowbreak{}SAFIRS60~\cite{safir_s60_design} & Threading machine adapted from a textile system for guiding wires and cables through sleeves. & Thread cable through sleeve\\[3pt]
Carton\allowbreak{}Forming\allowbreak{}Machine & Carton-forming machine with transfer and adhesive-dispensing mechanisms for assembling trays. & Form carton tray\\[3pt]
Haas\allowbreak{}DT1~\cite{haas_dt1} & Machining center with spindle and workholding for drilling and tapping. & Drill and tap hole\\[3pt]
Schmidt\allowbreak{}Servo\allowbreak{}Press616~\cite{schmidt_servopress616} & Vertical servo press for press-fitting and extracting components. & Press fit bearing; Extract bushing\\[3pt]
Counterbalance\allowbreak{}Forklift & Wheeled lifting vehicle with mast and forks for pallet handling. & Unload container pallet; Load container pallet\\[3pt]
Kr\allowbreak{}AZ64431~\cite{chrono_kraz_model} & Articulated tractor-trailer for container transport. & Receive and transport container\\[3pt]
Vanderlande\allowbreak{}Bagload~\cite{vanderlande_bagload,rosindustrial_kuka_models} & Rail-mounted baggage-handling arm with a conveyor tray and pusher for transferring luggage. & Feed baggage to scanner\\[3pt]
Towbarless\allowbreak{}Aircraft\allowbreak{}Tractor & Tow vehicle that captures and lifts an aircraft nose wheel for ground maneuvering. & Push back aircraft\\[3pt]
Toyota\allowbreak{}RRE160\allowbreak{}H & Reach truck with a moving mast and forks for placing pallets on high racks. & Store high rack pallet\\[3pt]
Toyota\allowbreak{}Turret\allowbreak{}Forklift & Narrow-aisle forklift with traversing and rotating forks for accessing racks from the side. & Retrieve side rack pallet\\[3pt]
Combilift\allowbreak{}C4000\allowbreak{}E & Multidirectional forklift for transporting long stock through confined warehouse routes. & Deliver long stock\\[3pt]
Manitou\allowbreak{}Telehandler~\cite{manitou_mt930_model} & Wheeled telescopic handler with forks or a suspended-load hook for reaching over obstacles. & Deliver pallet across barrier; Lower pump into pit\\[3pt]
Automated\allowbreak{}Parking\allowbreak{}System & Multilevel parking installation with vehicle lifts and transfer pallets. & Store and retrieve cars\\[3pt]
Mecalux\allowbreak{}SCX & Aisle stacker crane with a lift platform and telescopic forks for warehouse pallet retrieval. & Retrieve warehouse pallet\\[3pt]
Branching\allowbreak{}Conveyor\allowbreak{}System & Conveyor network with gates and diverters for routing parcels. & Route parcels by label\\[3pt]
RTG\allowbreak{}Container\allowbreak{}Crane & Rubber-tired gantry crane with a trolley and spreader for container stacking and transfer. & Stack container; Load railcar container\\[3pt]
Ship\allowbreak{}To\allowbreak{}Shore\allowbreak{}Crane & Quayside crane with a suspended spreader for ship-to-shore container transfer. & Unload ship container\\[3pt]
Overhead\allowbreak{}Bridge\allowbreak{}Crane & Overhead bridge crane with interchangeable lifting tools for moving industrial loads. & Load hooked cargo onto truck\\[3pt]
Harbor\allowbreak{}Slewing\allowbreak{}Crane~\cite{misterh_harbor_crane} & Slewing harbor crane with cargo-handling tools for unloading containers and bulk materials. & Unload container to quay; Unload bulk cargo\\[3pt]
Gantry\allowbreak{}Crane~\cite{alanuscanga_gantry_crane} & Gantry crane with lifting and turning attachments for positioning beams and tunnel segments. & Place precast beam; Place tunnel segment\\[3pt]
Tower\allowbreak{}Crane~\cite{gazebo_tower_crane} & Tower crane with a slewing jib, trolley and hook hoist for lifting loads to elevated work areas. & Lift basket to floor\\[3pt]
Truck\allowbreak{}Mounted\allowbreak{}Crane~\cite{ibarra_fl70} & Truck-mounted telescopic boom and winch for lifting and positioning loads. & Place rooftop HVAC unit\\[3pt]
VMTCET200~\cite{vmc_cet200} & Author-designed wheeled excavator with digging and pipe-handling tools. & Load stone pile; Connect drainage pipe\\[3pt]
Wheeled\allowbreak{}Demolition\allowbreak{}Robot & Wheeled demolition robot with crushing, shearing and debris-handling attachments. & Demolish marked wall; Cut rebar\\[3pt]
Wheeled\allowbreak{}Breaker\allowbreak{}Carrier~\cite{carpenter_liebherr956} & Wheeled carrier with an articulated breaker and clearing blade for road demolition. & Break road repair trench\\[3pt]
Clamshell\allowbreak{}Loader\allowbreak{}Truck & Truck-mounted articulated loader with a clamshell grab and cargo bed for handling loose material. & Fill gabion compartments\\[3pt]
Single\allowbreak{}Drum\allowbreak{}Road\allowbreak{}Roller & Articulated road roller with a front drum and rear tires for compacting roadbase. & Compact roadbase\\[3pt]
Dump\allowbreak{}Truck~\cite{bairouk_snowtruck} & Tipper truck with an elevating bed and opening tailgate for delivering aggregate. & Deliver aggregate to bays\\[3pt]
Menzi\allowbreak{}Muck\allowbreak{}HEAP~\cite{jud2021heap,johns2023excavation} & Walking excavator with a rotating and tilting grapple for work on uneven terrain. & Repair dry stone wall\\[3pt]
Cat\allowbreak{}D6\allowbreak{}Dozer & Tracked earthmoving vehicle with an adjustable front blade. & Grade earthwork; Backfill trench\\[3pt]
Cat320\allowbreak{}Excavator~\cite{mcearthmoving_cat320} & Tracked excavator with bucket and pipe-grab attachments for excavation and pipe placement. & Place drainage pipe\\[3pt]
Vogele\allowbreak{}Super1800\allowbreak{}Dash5\allowbreak{}X & Tracked paving machine with a screed for laying asphalt. & Pave along curb\\[3pt]
Falcon100~\cite{highwaycare_falcon100} & Road vehicle with mechanisms for deploying and collecting traffic cones. & Deploy straight cone line; Retrieve traffic cones\\[3pt]
Built\allowbreak{}Robotics\allowbreak{}RPD35~\cite{built_solar_piling} & Tracked machine that grips and hammers foundation piles into the ground. & Drive solar foundation piles\\[3pt]
Built\allowbreak{}Robotics\allowbreak{}RPS25~\cite{built_solar_piling} & Tracked pile-stabilizing machine with an open guide and split stabilizer for supporting pile connections. & Seat pile splice\\[3pt]
FBR\allowbreak{}Hadrian\allowbreak{}X~\cite{fbr_hadrian} & Truck-mounted long-reach arm for placing and bonding masonry blocks. & Complete masonry corner\\[3pt]
Hilti\allowbreak{}Jaibot~\cite{hilti_jaibot} & Mobile drilling platform with a lift mast and overhead drill for installing ceiling anchors. & Drill overhead anchor holes\\[3pt]
AES\allowbreak{}Maximo~\cite{aes_maximo_design,rosindustrial_kuka_models} & Solar-module installation system combining storage, vacuum handling and fastening arms. & Place solar modules\\[3pt]
Okibo\allowbreak{}EG6~\cite{okibo_eg6} & Mobile wall-finishing robot with spraying and sanding tools. & Paint wall patches\\[3pt]
Smartlift\allowbreak{}SL608\allowbreak{}HLE & Glass-handling vehicle with suction cups and powered rotation for positioning facade panels. & Seat facade glass\\[3pt]
Sandvik\allowbreak{}DS412i & Rock-bolting rig with a feed mechanism and anchor-installation tool for underground support. & Install roof bolt\\[3pt]
TERMES~\cite{werfel2014termes} & Small wheel-leg robots that carry bricks and build structures cooperatively. & Build wall cooperatively\\[3pt]
Westinghouse\allowbreak{}Pegasys~\cite{westinghouse_pegasys,hawkins2008manipulator} & Anchored walking robot with probes for inspecting steam-generator tubes. & Inspect steam generator tubes\\[3pt]
GE\allowbreak{}Magic\allowbreak{}Senior~\cite{nova_magic,hatley1997crawler} & Expandable tracked robot for traversing narrow generator air gaps and inspecting defects. & Inspect generator airgap defects\\[3pt]
Liebherr\allowbreak{}A922\allowbreak{}Rail\allowbreak{}SB60 & Rail-capable excavator with an attachment for replacing railway sleepers. & Replace rail sleeper\\[3pt]
Plasser\allowbreak{}Unimat & Railway tamping machine with lifting, lining and tamping mechanisms for turnout maintenance. & Tamp turnout ballast\\[3pt]
Sewer\allowbreak{}Robotics\allowbreak{}R125~\cite{sewer_r125} & Pipe-traversing robot with a water-jet head for sewer maintenance. & Jet clear pipe sediment\\[3pt]
Heil\allowbreak{}Sentien\allowbreak{}ASL & Side-loading refuse truck with a bin-handling arm and waste compactor. & Empty waste bin\\[3pt]
Winch\allowbreak{}Snow\allowbreak{}Groomer & Tracked snow groomer with a blade, shaping tool and assist winch for maintaining ski terrain. & Repair snow ruts; Set ski tracks\\[3pt]
X\allowbreak{}Human\allowbreak{}Lingkong\allowbreak{}K3~\cite{xhuman_k3} & Facade-attached robot with cleaning and fastening tools for building maintenance. & Clean facade glass\\[3pt]
Runway\allowbreak{}Maintenance\allowbreak{}Vehicle & Runway maintenance vehicle with collection, sweeping and water-jet tools for surface cleaning. & Collect runway debris\\[3pt]
Forestry\allowbreak{}Forwarder~\cite{kurinov2025logloading} & Forestry vehicle with a crane, grapple and load bunk for collecting and transporting logs. & Load logs\\[3pt]
Ponsse\allowbreak{}Scorpion\allowbreak{}King\allowbreak{}H7 & Wheeled forestry machine with a boom-mounted head for felling and processing trees. & Fell tree; Buck stem to length\\[3pt]
Woody1\allowbreak{}Tree\allowbreak{}Climbing\allowbreak{}Pruner~\cite{kushihashi2006woody} & Trunk-climbing robot with gripping frames and a saw for pruning tree branches. & Prune selected branch\\[3pt]
Agri\allowbreak{}Bot\allowbreak{}Rotary\allowbreak{}Mower & Wheeled field robot with an adjustable cutting disc for weed control. & Mow inter row weeds\\[3pt]
Precision\allowbreak{}Sprayer & Wheeled agricultural sprayer with cameras, a tank and independently controlled nozzles for targeted spraying. & Spot spray weeds\\[3pt]
Ripe\allowbreak{}Robotics\allowbreak{}Eve\allowbreak{}Mk5~\cite{ripe_eve} & Wheeled robot with a reaching arm and fruit gripper for orchard harvesting. & Harvest apples\\[3pt]
DFKI\allowbreak{}Shivaa~\cite{janzen2025shivaa,dfki_beltmanipulator} & Wheeled harvesting platform with paired arms for picking fruit from crop rows. & Harvest strawberries; Harvest tomatoes\\[3pt]
Gardening\allowbreak{}Pruner~\cite{strisciuglio2018trimbot,kinova_ros_models,flyingcat_pruning_shears,eisfeld_pruning_shears} & Wheeled robot with an arm and pruning shears for shaping shrubs. & Prune spherical shrub\\[3pt]
Mammotion\allowbreak{}Yuka\allowbreak{}Sweeper~\cite{mammotion_yuka_manual} & Lawn robot with mowing discs, a sweeper and a collection hopper for lawn maintenance. & Collect fallen leaves\\[3pt]
DVRK\allowbreak{}Dual\allowbreak{}PSM~\cite{kazanzides2014dvrk,orbit_surgical_models} & Paired surgical manipulators with an endoscope for tissue and instrument handling. & Clip blood vessel; Incise tissue\\[3pt]
DVRK\allowbreak{}Classic\allowbreak{}PSM~\cite{kazanzides2014dvrk,ferro2023dvrksimulator} & Single patient-side surgical manipulator with a setup arm and interchangeable surgical tools. & Retrieve surgical needle; Clip blood vessel\\[3pt]
Aescape\allowbreak{}Massage\allowbreak{}System~\cite{whipsaw_aescape} & Dual-arm system with a treatment bed and contact heads for body massage. & Massage back\\[3pt]
Toyota\allowbreak{}HSRB~\cite{toyota_hsr_models} & Mobile service robot with a lifting torso, arm and gripper for fetching and clearing objects. & Deliver medicine carton; Clear dining table\\[3pt]
ADA\allowbreak{}Wheelchair~\cite{ada_robot_assets} & Wheelchair-mounted arm and gripper for assisting everyday activities. & Bring mug to mouth; Call and enter elevator\\[3pt]
Wall\allowbreak{}E~\cite{zeps_walle} & Fiction-inspired tracked robot with two arms and front storage for collecting and sorting objects. & Stow recyclables; Sort litter\\[3pt]
Nordic\allowbreak{}Dino\allowbreak{}WB\allowbreak{}Electric & Mobile aircraft washer with a hydraulic arm and dual brushes for cleaning fuselage surfaces. & Clean aircraft fuselage\\[3pt]
Saros\allowbreak{}Z70\allowbreak{}Inspired~\cite{roborock_sarosz70} & Mobile floor cleaner combining a pickup arm, gripper and rotating mops. & Clear cup and clean spill\\[3pt]
Yarbo\allowbreak{}Snow\allowbreak{}Removal\allowbreak{}Robot~\cite{yarbo_2024_manual} & Tracked snow-removal robot with snowblower and plow attachments for clearing walkways. & Clear snow from walkway\\[3pt]
Karcher\allowbreak{}CW3 & Gantry car-wash system with contour-following brushes and a dryer. & Wash sedan upper body\\[3pt]
Magirus\allowbreak{}M32\allowbreak{}L & Ladder truck with stabilizing outriggers and a leveling rescue basket for elevated access. & Position basket at low rise window\\[3pt]
Rosenbauer\allowbreak{}Panther6x6\allowbreak{}Stinger54 & Airport fire truck with an articulated water turret and cabin-piercing lance. & Extinguish aircraft engine fire; Pierce and extinguish cabin fire\\[3pt]
Shark\allowbreak{}Colossus~\cite{shark_colossus} & Tracked emergency-response robot with firefighting and ventilation attachments. & Extinguish warehouse fire; Ventilate building\\[3pt]
Hydronalix\allowbreak{}Beach\allowbreak{}EMILY~\cite{hydronalix_emily} & Water-jet rescue craft with buoyant supports for a person. & Return person to shore\\[3pt]
De\allowbreak{}Havilland\allowbreak{}DHC515~\cite{flightgear_cl415} & Amphibious firefighting aircraft with scoops and tanks for collecting and dropping water. & Scoop water; Drop water on forest target\\[3pt]
Teodor\allowbreak{}EVO~\cite{av_teodorevo} & Tracked intervention robot with a telescopic arm, gripper and cameras for inspecting suspect objects. & Inspect suitcase\\[3pt]
Canadarm2\allowbreak{}Dextre~\cite{nasa_iss_igoal,csa_canadarm2,csa_dextre} & Long robotic arm carrying two smaller servicing arms for orbital maintenance. & Replace equipment module; Transfer payload\\[3pt]
Astrobee\allowbreak{}Bumble~\cite{bualat2018astrobee} & Free-flying station robot with its original perching arm and gripper for anchoring and cargo handling. & Transport cargo box\\[3pt]
Northrop\allowbreak{}Grumman\allowbreak{}MRV~\cite{nrl_mrv2025} & Dual-arm spacecraft for satellite capture, towing and installation of servicing hardware. & Tow and release satellite; Install mission extension pod\\[3pt]
Astrobee\allowbreak{}Three\allowbreak{}Finger~\cite{bualat2018astrobee,kam2025threefinger} & Free-flying station robot with a reconstructed three-finger gripper for cargo handling. & Transport cargo box\\[3pt]
Lunar\allowbreak{}Excavator & Wheeled lunar rover with an articulated bucket arm for collecting regolith. & Collect regolith mobile\\[3pt]
Lunar\allowbreak{}Manipulator & Wheeled lunar rover with an arm and parallel gripper for deploying surface equipment. & Deploy seismic station; Install solar panel\\[3pt]
GITAIR1~\cite{higa2022gitair1} & Dual-arm lunar rover for equipment installation and surface sampling. & Install solar panel stationary; Collect regolith stationary\\[3pt]
NASA\allowbreak{}Perseverance~\cite{nasa_perseverance_model} & Planetary rover with an articulated sampling arm and onboard sample handling. & Collect regolith; Deposit sample tube\\[3pt]
NASARASSOR~\cite{mueller2013rassor,mueller2016rassor2} & Regolith excavation robot with front and rear bucket drums for digging and material delivery. & Excavate and deliver regolith\\[3pt]
NASAARMADAS~\cite{gregg2024armadas} & Coordinated robotic assembly system for installing modular lattice structures and solar modules. & Install support cell; Install solar module\\[3pt]
Apollo\allowbreak{}Lunar\allowbreak{}Module~\cite{nasa_apollo_model} & Lunar lander with landing legs, a descent engine and attitude-control thrusters. & Land from vertical descent\\[3pt]
Reach\allowbreak{}Bot~\cite{chen2024reachbot,morton2024reachbot} & Robot with extendable booms and distributed rock anchors for traversal and observation in confined terrain. & Observe survey target\\[3pt]
Dual\allowbreak{}Arm\allowbreak{}Work\allowbreak{}Class\allowbreak{}ROV & Thruster-driven underwater vehicle with two arms for subsea maintenance. & Reconnect water coupler; Recover discarded net\\[3pt]
Rex\allowbreak{}ROV\allowbreak{}Oberon7~\cite{manhaes2016uuv,uuv_manipulators} & Thruster-driven underwater vehicle with an arm and gripper for benthic sampling and instrument handling. & Validate benthic chambers; Measure sediment profiles\\[3pt]
DM\allowbreak{}Control\allowbreak{}Fish~\cite{tunyasuvunakool2020dmcontrol} & Fish-shaped robot with an articulated tail and fins for swimming and visual observation. & Record fish cleaning interaction; Inspect net strands\\[3pt]
Zima\allowbreak{}Blue\allowbreak{}Cleaner & Fiction-inspired underwater robot with an arm and brush for cleaning nets and submerged infrastructure. & Clean aquaculture net; Clear drain check valve\\[3pt]
SMDQ\allowbreak{}Trencher1400 & Tracked seabed cable trencher with jetting legs and thrusters for clearing sediment. & Jet clear cable trench\\[3pt]
Seaeye\allowbreak{}Falcon\allowbreak{}HLK43000~\cite{saab_falcon,saab_hlk43000} & Inspection underwater vehicle with a five-function manipulator for measurement and repair. & Measure pipe wall thickness; Patch aquaculture net\\[3pt]
Clearbot\allowbreak{}Class3 & Twin-hull vessel with a conveyor and collection basket for removing floating litter. & Collect floating litter\\[3pt]
KCS\allowbreak{}Container\allowbreak{}Ship~\cite{nmri_kcs_geometry} & Container-ship research model with a propeller and rudder for harbor maneuvering. & Berth vessel\\[3pt]
Erickson\allowbreak{}S64\allowbreak{}E\allowbreak{}Air\allowbreak{}Crane~\cite{flightgear_s64} & Utility helicopter for suspended-load lifting and aerial firefighting. & Extinguish forest fires; Install tower section\\[3pt]
M600\allowbreak{}Spi\allowbreak{}Robs~\cite{wang2025spirobs} & Hexarotor aircraft carrying a flexible tentacle for inspection and suspended object handling. & Inspect elevated equipment; Deliver parts bucket\\[3pt]
M600\allowbreak{}Sling~\cite{lfrecalde_m600} & Hexarotor aircraft with a suspended sling for lifting and placing loads. & Place sling load\\[3pt]
M600\allowbreak{}Spi\allowbreak{}Robs\allowbreak{}Array~\cite{wang2025spirobs} & Hexarotor aircraft with an array of six flexible tentacles for grasping and aerial placement. & Collect rooftop litter; Install lightweight module\\[3pt]
UMI\allowbreak{}On\allowbreak{}Air~\cite{gupta2026umionair} & Multirotor aircraft with a robotic arm and gripper for aerial manipulation. & Install and activate lamp; Harvest citrus\\[3pt]
FA\allowbreak{}Hexa\allowbreak{}Viper\allowbreak{}X300\allowbreak{}Vacuum~\cite{wang2026ambench,interbotix_manipulators} & Aerial platform with a top-mounted robotic arm and vacuum cup for work on overhead surfaces. & Apply adhesive patch\\[3pt]
M4\allowbreak{}Morphobot~\cite{sihite2023morphobot} & Robot combining wheels, legs and rotors for ground travel and flight. & Deliver cargo across trench; Tow tool cart\\[3pt]
Morpho\allowbreak{}Ball~\cite{tzy_morphoball} & Spherical robot with internal driven axes for rolling along inspection routes. & Traverse ramp\\[3pt]
CMUHEBI\allowbreak{}Snake~\cite{ansari_snake_models} & Segmented snake robot for traversing pipes and uneven terrain. & Traverse pipe network; Traverse gravel slope\\[3pt]
Olympus\allowbreak{}Jumping\allowbreak{}Robot~\cite{olsen2025olympus} & Four-legged robot with elastic leg mechanisms for jumping onto elevated surfaces. & Jump onto platform\\[3pt]
Tesla\allowbreak{}Roadster\allowbreak{}Thruster\allowbreak{}Concept~\cite{eduardmur_roadster} & Roadster-inspired concept vehicle combining wheels and thrusters for maneuvering. & Park car parallel to curb\\[3pt]
Doc\allowbreak{}Ock~\cite{unitree_ros_models} & Fiction-inspired robot with four long back-mounted arms for suspended work. & Inspect bridge coating; Rescue cat carrier\\[3pt]
Array\allowbreak{}Bot~\cite{xue2024arraybot} & Tabletop array of moving vertical pins for transporting and orienting objects. & Transfer parcel\\[3pt]
Handroid~\cite{li2026handroid} & Reconfigurable robot represented as a desktop humanoid or an arm-mounted dexterous hand. & Hang mug on hook\\[3pt]
Detachable\allowbreak{}Crawling\allowbreak{}Hand~\cite{gao2026detachable} & Robotic hand that crawls independently and docks to an arm for tool use. & Retrieve keyring\\[3pt]
Modular\allowbreak{}Foldable\allowbreak{}Surface~\cite{wang2026foldablesurface} & Pair of folding robotic surfaces for transferring and reorienting objects. & Transfer carton\\[3pt]
Pneumatic\allowbreak{}Pipe\allowbreak{}Crawler~\cite{li2023softpipe,liu2022wormpipe} & Soft inspection robot that advances through pipes by anchoring and extending its body. & Inspect branch gasket\\[3pt]
Dielectric\allowbreak{}Micro\allowbreak{}Crawler~\cite{tang2022microcrawler} & Miniature soft pipe crawler with dielectric-elastomer actuation, radial anchors and axial extension. & Inspect tube weld\\[3pt]
Sopra\allowbreak{}Soft\allowbreak{}Arm~\cite{toshimitsu2021sopra} & Pneumatic continuum arm with an end camera for inspecting spaces behind constrained openings. & Inspect rear terminal\\[3pt]
Multigait\allowbreak{}Soft\allowbreak{}Quadruped~\cite{shepherd2011multigait} & Pneumatic soft quadruped with limb and back chambers for crawling through low-clearance spaces. & Inspect hidden support\\[3pt]
Space\allowbreak{}X\allowbreak{}Super\allowbreak{}Heavy\allowbreak{}Catch~\cite{clarence_starship,mikenotbrick_tower} & Reconstructed booster and launch tower with actuated catch arms for receiving and supporting the returning booster. & Catch booster\\[3pt]
\end{longtable}
\endgroup

\subsection{Embodiment and scene curation}
\label{app:curation}

\paragraph{Embodiment preparation.}
Embodiment assets are prepared from the following sources, in order of preference.
\begin{enumerate}
    \item \emph{Official physical models.} URDF, USD, or MJCF assets from manufacturer or platform developer repositories, SDKs, or model releases provide the starting point. Available kinematic chains, collision geometry, inertial properties, and actuator definitions are retained and checked against the corresponding documentation.
    \item \emph{CAD or visual models.} CAD assemblies, Blender projects, or published meshes of the same model are split into articulated subassemblies. Joint axes, parent--child relationships, motion limits, collision proxies, and drives are added to turn the visual assembly into an actuated model. Collision geometry uses separate primitives or meshes to preserve task-relevant openings and cavities.
    \item \emph{Reconstruction from references.} If no suitable digital asset exists, the model is built from manufacturer photographs, dimensioned drawings, and descriptions of its mechanisms. Reference dimensions constrain the overall proportions and component placement, while documented mechanism layouts guide the articulation. Model substitutions, structural edits, and reconstructions undergo human review before physical testing.
\end{enumerate}

Missing physical parameters are obtained from manufacturer specifications or published model documentation where available. For components without link-level inertial data, mass is approximated from dimensions and material properties, with published assembly masses constraining the component mass distribution where available. Inertia tensors are calculated using geometric solid approximations, such as boxes and cylinders, and the parallel-axis theorem for composite parts. Actuator models specify joint travel, velocity limits, finite force or torque limits, and drive gains. Available manufacturer ratings constrain the motion and effort limits.

\paragraph{Visual and physical embodiment review.}
Physical consistency checks cover scale, mass distribution and inertia, and joint axes and limits. Isaac Sim renders, mechanism and end-effector close-ups, and collision overlays are reviewed for proportions, assembly, materials, and alignment between visual and collision geometry. Actuation tests in Newton assess joint tracking, motion range, and stability under the configured control modes and limits. Joint states and rendered motion are reviewed together for coupled or passive joint behavior, connection integrity, and unintended penetration. Platform-specific demonstrations cover functions such as driving, takeoff and hover, grasping, tool actuation, or spraying.

\paragraph{Scene and object curation.}
Base scenes and object geometry use assets from 3D libraries, including BlenderKit, Poly Haven, and BlendSwap, or are built from real-world references. Specialized settings such as container terminals, subsea worksites, surgical suites, and planetary surfaces are assembled to match their intended operations. Scene preparation establishes physical scale using product specifications or reference objects of known size, and sets object placement and material roughness and wear. Relative proportions, support surfaces, and operating clearances are reviewed together. Static ground collisions are aligned with the visible terrain. Objects that must move, open, or be manipulated remain separately addressable, preserving their component structure and task-relevant geometry. Rendered views and collision overlays support review of the layout, materials, and support geometry. Task-specific physical interactions are added during assembly (Appendix~\ref{app:task-assembly}).

\subsection{Task design, assembly, and multi-physics modeling}
\label{app:task-assembly}

\paragraph{Task selection.}
Tasks are selected from real-world operations supported by each embodiment, reusing prepared scenes where appropriate. Task design specifies the object interactions and physical mechanisms needed to accomplish the goal, together with available sensing and task-specific evaluation criteria. Selection emphasizes distinct operations within each embodiment.

\paragraph{Modular assembly and multi-physics simulation.}
Each task adds a USD layer over the prepared embodiment and scene packages. This layer defines the interactive objects, fixtures, task-specific collisions, and initial poses and states. Newton integrates the task dynamics, and Isaac Sim renders camera images from the resulting states on the same simulation clock. Physical representations are selected according to the required interactions:
\begin{itemize}
    \item \emph{Rigid bodies and articulations:} Simulated with Newton \texttt{SolverMuJoCo} for rigid-body contact and joint dynamics.
    \item \emph{Liquid transfer:} Represented by spherical particles with defined mass and contact radius, integrated with Newton XPBD. Particle mass and fluid density determine the represented liquid volume.
    \item \emph{Cloth and flexible fabrics:} Modeled as triangular meshes integrated with Newton VBD with self-collision and deformable visual binding.
    \item \emph{Deformable solids and granular media:} Deformable solids use Newton MPM material points. Granular materials use material-point or discrete XPBD particle representations, with contacts to rigid tools.
    \item \emph{Elastic rods and vegetation:} Modeled as mass nodes and segments integrated with Newton XPBD, with additional constraints for bending, contact, and task-relevant breakage.
    \item \emph{Underwater effects:} Buoyancy and hydrodynamic drag contribute forces and torques according to modeled displacement and motion relative to the fluid.
    \item \emph{Gravity settings:} Gravity is set for the modeled operating environment, including zero-gravity, lunar, and Martian settings.
\end{itemize}
For coupled solvers, the integration order and exchange of states and contact reactions are specified, with each rigid body integrated by a single solver.

\paragraph{Camera placement and layout review.}
Agent cameras are mounted on embodiment links or at fixed sites where external monitoring is appropriate. Their views retain occlusions caused by objects and links. Overview cameras used for figures are excluded from agent observations. Before physical validation, multi-view renders are reviewed for initial object placement and support, operating clearances, and visibility of the interaction area. Layout, camera framing, and field of view are adjusted where needed.

\subsection{Physical validation and pre-evaluation review}
\label{app:bench-ready}

\paragraph{Actuator-only physical validation.}
Physical feasibility is assessed through task execution from the defined initial state. Preparatory analysis covers the required workspace, robot collision clearance, and tool contacts, using forward and inverse kinematics where applicable. An engineered controller or planner completes the task and any required hold using the embodiment's actuators within their drive limits. The resulting motion, contacts, and outcome are assessed from the execution video and simulation trajectory.

\paragraph{Per-task human review.}
Before model evaluation, each task undergoes human review of three items.
\begin{enumerate}
    \item \emph{Instruction.} Goals, constraints, and the simulated time limit must be clear, without prescribing a solution or disclosing evaluator-only tolerances.
    \item \emph{Task-specific success criteria.} Criteria are reviewed for alignment with the task goal, including quantitative thresholds, hold durations, failure rules, and process constraints such as protecting non-target plants during mowing or pruning.
    \item \emph{Cameras.} Review covers the visibility of task objects and targets and whether the designated views support the intended operation.
\end{enumerate}

\section{Evaluation interface and protocol}
\label{app:interface}

\subsection{Task information and observations}
\label{app:information}

\begin{table}[ht]
\centering
\small
\caption{\textbf{Information access during an episode.} Observation channels follow each task's sensor configuration.}
\label{tab:information}
\begin{tabular}{@{}L{0.47\linewidth}L{0.47\linewidth}@{}}
\toprule
\textbf{Provided to the agent} & \textbf{Withheld from the agent}\\
\midrule
Instruction: goal, constraints, simulated time limit & Evaluator implementation and additional tolerances\\
Interface guide shared by all tasks & Privileged simulator states (object poses, internal contacts, and unexposed forces)\\
Control channels: type, unit, range, description & Controller internals and private task files\\
Control period and maximum number of steps per action & \\
Sensor descriptions: measured quantity, unit, data shape, and reference frame where applicable & \\
Model files (URDF and meshes), unless removed by the condition & Disruption type and settings\\
RGB images & Camera intrinsics\\
Joint-state feedback & \\
Force feedback, including fingertip tactile signals & \\
Other onboard sensing & \\
Control step, current command targets, simulated time, and terminal outcome & \\
\bottomrule
\end{tabular}
\end{table}

\paragraph{Instruction.}
The instruction states the goal, quantitative requirements, constraints, and task-specific simulation-time limit in plain language. Additional evaluator tolerances beyond the stated task requirements are withheld.

\paragraph{Interface guide.}
A shared guide describes the available tools, action format, and termination rules. Agents may explore embodiment responses before attempting the task, and exploration shares the same simulated time limit as task execution.

\paragraph{Task interface.}
A description call lists every control channel with its type, unit, range, and function, together with the control period and maximum number of steps per action. Public channel identifiers are generic, with their functions explained in the descriptions. Sensor descriptions specify the measured quantity, unit, data shape, and reference frame where applicable. Under nominal conditions, the embodiment's URDF and referenced meshes are available. The observation types below are provided in task-specific combinations (\tabref{tab:information}).

\paragraph{Camera images.}
RGB images are returned from the configured cameras. Camera configurations vary across embodiments and tasks in projection model, field of view, and mounting pose. They include pinhole cameras with narrow or wide fields of view, as well as wrist-mounted and rover-mounted fisheye cameras. Some URDFs include camera frames from which mounting poses may be inferred; camera intrinsics are withheld.

\paragraph{Joint-state feedback.}
Joint-state feedback consists of numerical position and velocity readings for the exposed joints. Angular quantities use rad and rad/s; linear quantities use m and m/s. These are measurements of the embodiment's response, distinct from the commanded targets. Joint readings and the force feedback below use the same observation interface, with scalar, vector, or array values according to the sensor.

\paragraph{Force and contact sensing.}
\label{app:force-sensing}
Task-specific force feedback uses virtual sensors suited to the embodiment and operational needs. In dexterous manipulation, wrist sensors return three-axis force (N) and torque (N\,m) in local sensor coordinates, measuring the connection load, including downstream gravity and inertia. Fingertip tactile signals take the form of a spatial array of three-component contact forces (N) in the local fingertip frame, with resultant force, compressive normal load, and a binary contact state derived from the array. Other tasks provide scalar loads or joint drive effort as appropriate. For example, the bearing press reports axial load, while massage heads report external-force vectors in local tool frames after gravity and inertia compensation. The available channels and measurement definitions follow each task's sensing configuration.

\paragraph{Other onboard sensing.}
Additional onboard observations include range and inertial measurements, such as those provided during vehicle parking. Lunar landing additionally provides laser ranging and local terrain scans.

\subsection{Control channels, actions, and tools}
\label{app:control}

\begin{table}[ht]
\centering
\small
\caption{\textbf{Control channel types.} Representative controls, units, and uses.}
\label{tab:control-types}
\begin{tabular}{@{}L{0.16\linewidth}L{0.18\linewidth}L{0.60\linewidth}@{}}
\toprule
\textbf{Type} & \textbf{Unit} & \textbf{Typical use}\\
\midrule
Position & rad, m & Arm, finger and leg joints; steering; booms, buckets and linear actuators\\
Velocity & rad/s, m/s & Wheels and tracks; propellers and rotors; spindles, drums and conveyors; hoists; body velocity of aerial, underwater and orbital vehicles\\
Switch & on/off, discrete & Vacuum cups, magnets, valves, welding arcs, pumps and tool modes\\
Thrust & N, duty cycle & Reaction-control thrusters, descent engines, underwater thrusters and jet throttles\\
\bottomrule
\end{tabular}
\end{table}

\paragraph{Channel types.}
Tasks in EmbodiVerse expose control channels suited to the embodiment and operation (\tabref{tab:control-types}). Position and velocity channels can be combined, for example for a driven base carrying an arm or tool. A nonzero velocity target remains active until changed, so stopping requires an explicit zero-velocity target.

\paragraph{Action format.}
Each control step advances simulation time by a fixed control period $\Delta t$, corresponding to a control frequency of $1/\Delta t$. An action maps channel identifiers to absolute targets and specifies $n$ control steps to execute, up to a task-specific maximum, corresponding to $n\Delta t$ of simulated execution unless the episode terminates earlier. Omitted channels retain their current command targets; an empty map advances time while holding all targets. Position commands are interpolated smoothly within configured rate limits, with actual tracking governed by the available drive effort. The response reports the steps actually executed, the current command targets, and updated observations. A short statement of intent accompanies each action without affecting control.

\paragraph{Tools and sandbox.}
\label{app:tools}

Two Model Context Protocol (MCP) servers provide task interaction and sandbox computation. The task server exposes the guide, interface description, observations, actions, permitted model files and images, and the give-up operation. The sandbox server provides an isolated Python and shell environment for computations such as URDF parsing, kinematics, image processing, and planning. Computation uses information supplied through the public interface, without direct access to simulator internals or private task files. The interface supports direct targets, code-based control, and learned policies. Task interaction uses the shared tools, and external web search is disabled.

\subsection{Success criteria and episode termination}
\label{app:goals}
\label{app:termination}
Task-specific success and failure criteria are defined before evaluation and applied by an independent evaluator. They check the required outcome, any intermediate constraints, and any required hold duration. For example, placement may require stable support within a target region after release, while a contact task may impose force limits. The evaluator uses the task-relevant simulation state or outputs; the agent receives the permitted observations and terminal outcome.

\begin{longtable}{@{}L{0.23\linewidth}L{0.73\linewidth}@{}}
\caption{\textbf{Functional success checks.} Representative outcome and constraint checks; tolerances are task-specific.}\label{tab:goals}\\
\toprule\textbf{Task family}&\textbf{Outcome and constraint checks}\\\midrule\endfirsthead
\toprule\textbf{Task family}&\textbf{Outcome and constraint checks}\\\midrule\endhead
\bottomrule\endfoot
Transfer and place & The object reaches the target region and remains stably supported after release, with any drop or forbidden-contact constraints satisfied.\\[5pt]
Orient and insert & The object reaches the specified insertion depth and orientation within the allowed contact loads.\\[5pt]
Support and coordinate & A workpiece remains supported while the required complementary operation is completed.\\[5pt]
Open or operate & A mechanism reaches the required opening or operating state and satisfies any hold requirement.\\[5pt]
Lift and transport & The load is engaged, transported, and deposited while task-specific sway, tipping, and contact constraints hold.\\[5pt]
Excavate and deposit & The required quantity of material is transferred from the source to the destination within spill limits.\\[5pt]
Inspect and intervene & The required observation or measurement is obtained and any specified intervention is completed.\\[5pt]
Follow and treat & The implement covers the target region while protecting non-target objects and satisfying applicable contact or force limits.\\
\end{longtable}

The evaluator checks the criteria after each control step (\tabref{tab:goals}). Where continuous holding is required, elapsed simulation time is accumulated while the condition holds and reset otherwise. Action acceptance is reported separately from task success; the episode ends automatically when the evaluator's success criteria are met. A prohibited event, such as damage to a protected plant, can trigger immediate failure. Reaching the simulation-time limit or giving up with a stated reason also ends the episode in failure.

\subsection{Implementation of embodiment disruptions}
\label{app:fidelity}

EmbodiVerse-Disruptions is a 12-task subset of EmbodiVerse-500 used to examine model behavior under disrupted conditions. Disruptions are implemented at the model-file access (M), observation (O), and execution (E) interfaces. Nominal conditions involve no disruptions; single-dimension disruptions affect one dimension, and combined disruptions affect two.

\paragraph{Task and condition selection.}
The 12 tasks span all five application domains and are selected to vary embodiment morphology, actuation mechanisms, and camera layouts. Disruption conditions target information or components involved in the operation while preserving a feasible solution to the original task. Observation disruptions affect selected joint-state or force readings, or selected camera views, while preserving other observations. Joint locking or motion-range restrictions target one joint or a functionally related group, leaving other joints available for control. Visual disruption conditions account for the camera configuration: single-camera tasks use local masking, while multi-camera tasks remove one selected view; blur provides a further condition on one view. The retained image content and other feedback must remain sufficient for the task.

\paragraph{Disruption conditions.}
M withholds the embodiment's model files, including the URDF and referenced meshes, while retaining control descriptions and permitted observations. O transforms the observations before delivery: numerical channels receive fixed scaling and bias or additive noise, and image channels receive the selected view removal, fixed local mask, or blur. E changes command delivery or physical joint constraints, through a fixed simulation-time delay, joint locking, or restricted motion ranges.

Each task has seven single-dimension disruption conditions: model-file absence, two conditions for numerical sensor readings, two image conditions selected according to its camera layout, execution delay, and joint locking or motion-range restrictions. The three combined disruption conditions combine M+O, M+E, and O+E using selected single-dimension interventions at their existing strengths. Targets and strengths remain fixed throughout an episode, including the distribution parameters of random noise. The task instruction, goals, evaluation criteria, and simulation-time limit are unchanged from the nominal task; the disruption configuration is withheld from the agent.

\paragraph{Human review.}
Human review assesses the task relevance of the selected targets, the strength of the resulting effect, and the remaining observations and motion capabilities using paired nominal and disrupted observations and actuator responses. We verify the physical solvability of each disrupted variant using the validation procedure in Appendix~\ref{app:bench-ready}.

\subsection{Evaluation sets and agent configurations}
\label{app:agents}

\paragraph{Task selection.}
Both nominal subsets span all five application domains and diverse embodiment morphologies. EmbodiVerse-100 is nested within EmbodiVerse-500 and contains one representative task per selected embodiment. See Appendix~\ref{app:fidelity} for disruption task selection and validation.

The ten foundation models listed in \tabref{tab:agents} are included in the EmbodiVerse-100 evaluation under nominal conditions. GPT-6 Astra, Claude Opus 5.5, DeepSeek-V4.1-Flash, and GLM-5.3-Flash are evaluated on EmbodiVerse-500 under nominal conditions and on EmbodiVerse-Disruptions under single-dimension and combined disruptions.

\begin{table}[ht]
\centering
\small
\caption{\textbf{Agent configurations.} We show the harness and reasoning effort used for each model.}
\label{tab:agents}
\begin{tabular}{@{}lll@{}}
\toprule
\textbf{Model} & \textbf{Harness} & \textbf{Reasoning effort}\\
\midrule
GPT-6.2 Astra & Codex CLI & \texttt{max}\\
GPT-6.2 Sol & Codex CLI & \texttt{max}\\
GPT-6 Astra & Codex CLI & \texttt{max}\\
Claude Opus 5.5 & Claude Code & \texttt{max}\\
Claude Fable 5.2 & Claude Code & \texttt{max}\\
Gemini 4 Neon & Antigravity CLI & \texttt{xhigh}\\
Gemini 4 Carbon & Antigravity CLI & \texttt{high}\\
Grok 4.7 & Grok Build & \texttt{xhigh}\\
DeepSeek-V4.1-Flash & Claude Code & \texttt{max}\\
GLM-5.3-Flash & Claude Code & \texttt{max}\\
\bottomrule
\end{tabular}
\end{table}

All agents receive the task instruction and shared interface guide and access the common task and sandbox tools. Context compaction is enabled so that long episodes can continue beyond a single context window.

\subsection{Metrics and resource accounting}
\label{app:resources}

\begingroup
\setlength{\emergencystretch}{2em}
We report success rates on EmbodiVerse-100 and EmbodiVerse-500 under nominal conditions. For EmbodiVerse-Disruptions, success rates are reported separately under single-dimension and combined disruptions, with nominal performance shown for reference.
\par\endgroup

\paragraph{Resource accounting.}
Simulation time is the accumulated time advanced by the simulator during an episode, excluding model inference time. We report mean simulation time and API cost per episode. API cost follows official model-specific pricing.

\section{Supplementary experiments and qualitative analyses}
\label{app:analyses}

\subsection{Success rate and API cost on EmbodiVerse-100}
\label{app:embodiverse-100-cost-success}

\begin{figure}[!ht]
\centering
\includegraphics[width=\linewidth]{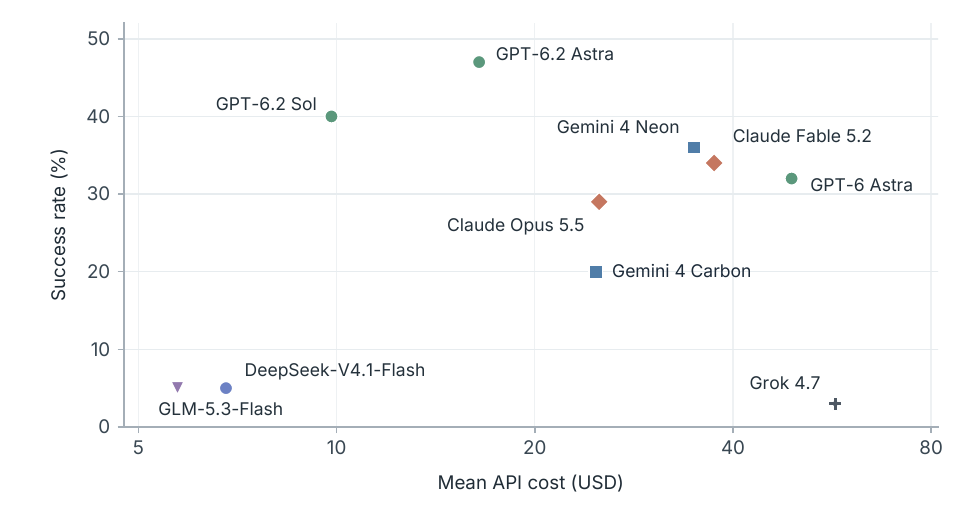}
\caption{\textbf{Success rate versus API cost on EmbodiVerse-100.} Each point represents one of ten models evaluated under nominal conditions. Mean API cost per episode is computed at list prices over successful and failed episodes. The horizontal axis uses a logarithmic scale.}
\label{fig:api-cost-success-100}
\end{figure}

\figref{fig:api-cost-success-100} compares success rate and mean API cost on EmbodiVerse-100. GPT-6.2 Sol achieves 40.0\% success at \$9.82 per episode. GPT-6.2 Astra scores 7.0 percentage points higher and costs \$6.64 more per episode.

\subsection{Applicability of pretrained VLA and WAM policies}
\label{app:vla-wam}

Pretrained vision-language-action (VLA) models and world action models (WAMs)~\cite{kim2024openvla,physicalintelligence2025pi05,zhang2025navfom,li2026tango,lyu2025dywa,lyu2026lda1b,ye2026dreamzero} have demonstrated strong generalization across standard robotic manipulators and humanoids. Here we examine whether these policies can generalize zero-shot to EmbodiVerse tasks without embodiment- or task-specific fine-tuning.

\paragraph{Structural incompatibility across open-world embodiments.}
Current VLA and WAM policies typically assume fixed camera setups and standardized action spaces tailored to tabletop arms, bimanual manipulators, or humanoids. By contrast, EmbodiVerse spans open-world embodiments with control channels across position, velocity, switch, and thrust commands (\tabref{tab:control-types}). Without embodiment-specific adaptation and fine-tuning, existing policies can hardly be deployed zero-shot on unseen open-world embodiments.

\paragraph{Qualitative experiments with VLA and WAM policies.}
On embodiments compatible with their control interfaces, we evaluated two publicly available zero-shot WAMs, Dream-1~\cite{dreamlabs2026dream1} and Poke-Aurora (via RoboAPI)~\cite{pokebot2026roboapi}, on EmbodiVerse tabletop tasks: banana cutting with a single-arm Franka Panda, carton closing with a bimanual ARX ACone, and a simplified banana pick-and-place variant. On banana cutting, we further varied task instructions and camera framing: for both policies, we compared the original goal-level instruction against a step-by-step prompt specifying the knife location and sub-goals; for Dream-1, we additionally tested a prompt detailing the single-arm channel and camera mapping under both default and closer overhead views alongside wrist views. While Poke-Aurora succeeded in 2 of 5 trials on the simplified pick-and-place variant, both policies failed on the full multi-step tasks across all tested prompts and camera setups, frequently missing grasps or stalling mid-execution. We further tested Poke-Aurora on two additional Franka Panda tasks, stool-leg assembly and bottle uncapping with reagent dosing. In both tasks, the arm moved without making meaningful task progress, failing to make contact with or engage the stool leg and failing to uncap the reagent bottles or dispense liquid.

To examine whether interface adaptation alone transfers to non-tabletop embodiments, we ran closed-loop trials with Poke-Aurora on an ADA wheelchair with a mounted arm (opening a cabinet drawer to retrieve a flashlight) and a truck-mounted clamshell grab (loading loose gravel into the truck bed), using custom inverse-kinematics adapters to map end-effector pose and opening commands to native actuators. Even with task-specific setup handled outside the policy, including locking the wheelchair base and camera gimbal or deploying outriggers, positioning the grab above the stone pile, and mounting a wide-angle view, the policy made no task progress in either setting. On the wheelchair task, the arm followed commanded trajectories cleanly yet never contacted the handle or opened the drawer. On the clamshell loader, many returned action batches violated the normalized opening bounds, and although the grab descended and closed, it neither lifted nor loaded any gravel into the truck bed.

\subsection{Tool-call sequences behind behavioral patterns}
\label{app:behavioral-patterns}

\begin{figure}[t]
\centering
\includegraphics[width=\linewidth]{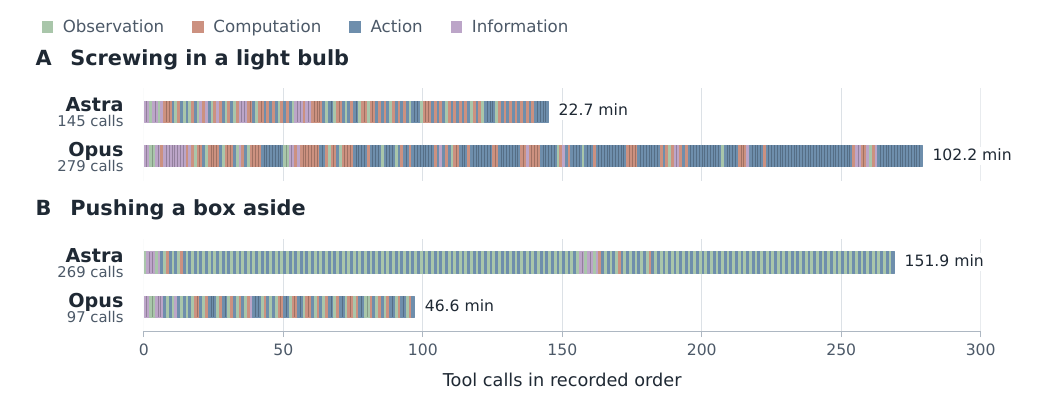}
\caption{\textbf{Tool-call sequences for selected episodes.} (A) Screwing in a light bulb. (B) Pushing a box aside. The durations on the right show the elapsed evaluation time for each task.}
\label{fig:tool-call-sequences}
\end{figure}

\figref{fig:tool-call-sequences} traces the tool calls for \mainorsupplement{the two tasks in \figref{fig:interaction-strategies}, }{}screwing in a light bulb and pushing a box aside. Each row shows one successful episode by GPT-6 Astra (Astra) or Claude Opus 5.5 (Opus). Equal-width blocks show individual calls ordered by start time. The colors distinguish observation (\texttt{observe}, \texttt{read\_preview}, and image reads), computation (\texttt{run\_code} and \texttt{run\_command}), action (\texttt{act}), and information (\texttt{skill}, \texttt{describe}, \texttt{model\_files}, and non-image file reads). Row length gives the total number of calls. The elapsed evaluation time includes inference, tool execution, and waiting.

Across EmbodiVerse-500, Claude Opus 5.5 devotes a larger share of tool calls to code execution than GPT-6 Astra (22.2\% vs.~8.5\%, \mainorsupplement{\figref{fig:episode-resources}}{as reported in the main article}). In the four illustrated episodes, GPT-6 Astra more often alternates between observation and action, whereas Claude Opus 5.5 relies more on sandbox computation and upfront planning.

\paragraph{Observe-then-execute vs.~upfront planning in box pushing.}
In pushing a box aside (\figref[B]{fig:tool-call-sequences}), the contrast between the two execution styles is stark. After initial task inspection, GPT-6 Astra alternates almost one-to-one between visual observation and action across the episode, making 129 observation calls (48.0\%) and 126 action calls (46.8\%) with only 5 computation calls (1.9\%) out of 269 total calls. This closed-loop observe-then-execute pattern produces repeated corrective maneuvers as the box drifts. By contrast, Claude Opus 5.5 allocates 25 computation calls (25.8\%) alongside 28 observation calls (28.9\%) to compute platform alignment and pushing motions ahead of execution, finishing the transfer in 37 action calls and 97 total calls.

\paragraph{Frequent checks vs.~batched actions in bulb turning.}
In screwing in a light bulb (\figref[A]{fig:tool-call-sequences}), contact-rich dexterous manipulation favors frequent feedback over long open-loop execution. GPT-6 Astra keeps its action runs short and interleaves visual checks with brief sandbox computations throughout the episode, using 24 observation calls (16.6\%), 53 computation calls (36.6\%), and 52 action calls (35.9\%) across 145 total calls. Claude Opus 5.5 instead front-loads information retrieval and computation (27 information calls and 68 computation calls in total) and executes long contiguous blocks of \texttt{act} calls with sparse visual verification, issuing 165 action calls (59.1\%) against only 19 observation calls (6.8\%) out of 279 total calls. Because unverified contact errors accumulate across extended action blocks, this batched plan-then-execute strategy leads to multiple replanning phases and more than three times as many action calls as GPT-6 Astra.

\subsection{Further analysis under embodiment disruptions}
\label{app:perturbation-robustness}

On EmbodiVerse-Disruptions, foundation models actively probe how an embodiment responds under hidden disruptions (\mainorsupplement{\secref{sec:disruptions}}{\secref{app:fidelity}}) and adapt their control strategies online, yet performance hinges on accurate fault diagnosis and cross-signal compensation. As shown in \tabref{tab:disruption-dimensions}, GPT-6 Astra and Claude Opus 5.5 achieve 33.3\% under M, 37.5\% and 35.4\% under O, and 29.2\% and 37.5\% under E, respectively. Among combined conditions, M+E has the lowest success rate for both models, at 16.7\%.

\begin{table}[!ht]
\centering
\caption{Success rates on EmbodiVerse-Disruptions by disruption dimension and combination.}
\label{tab:disruption-dimensions}
\small
\setlength{\tabcolsep}{3pt}
\begin{tabular*}{\linewidth}{@{\extracolsep{\fill}}ccrrrr@{}}
\toprule
\multirow{2}{*}[-2.6pt]{Condition} & \multirow{2}{*}[-2.6pt]{Tasks $\times$ conditions} & \multicolumn{4}{c}{Success rate (\%)} \\
\cmidrule(lr){3-6}
 & & GPT-6 Astra & Claude Opus 5.5 & DeepSeek-V4.1-Flash & GLM-5.3-Flash \\
\midrule
Nominal & $12 \times 1$ & 58.3 & 50.0 & 8.3 & 0.0 \\
M & $12 \times 1$ & 33.3 & 33.3 & 16.7 & 0.0 \\
O & $12 \times 4$ & 37.5 & 35.4 & 4.2 & 0.0 \\
E & $12 \times 2$ & 29.2 & 37.5 & 0.0 & 0.0 \\
M+O & $12 \times 1$ & 25.0 & 33.3 & 0.0 & 0.0 \\
M+E & $12 \times 1$ & 16.7 & 16.7 & 0.0 & 0.0 \\
O+E & $12 \times 1$ & 33.3 & 25.0 & 0.0 & 0.0 \\
\bottomrule
\end{tabular*}
\end{table}

\paragraph{Error misattribution and incomplete calibration.}
Hidden disruption types and parameters complicate the attribution of unexpected responses to observation or execution faults. Even with active probing, agents frequently misattribute unexpected responses or calibrate only partially. In the forklift task under command delay, GPT-6 Astra initially mistakes delayed lifting for insufficient actuation under load and repeatedly raises the lift target. Similarly, in a parallel-parking episode with scaling and bias on the steering readout, Claude Opus 5.5 calibrates the relationship between steering commands and sensor readings, yet still treats a zero reading as evidence that the wheels are straight, causing the vehicle to drift during intended straight-line travel. These cases expose a common diagnostic ambiguity: an unexpected response can arise from command execution or from the interpretation of observations. Reliable diagnosis requires observations that distinguish these explanations before further commands amplify the error.

\paragraph{Interaction cost of online identification.}
Adaptation without model files can require substantial additional interaction. Across the 12 tasks, withholding model files increases mean simulation time compared with nominal conditions, from 217.4 to 241.8 s (+11.2\%) for GPT-6 Astra and from 139.9 to 180.7 s (+29.1\%) for Claude Opus 5.5. During suitcase transfer, GPT-6 Astra succeeds both with and without model files, but simulation time increases from 206.5 to 1009.5 seconds and API cost from \$13.93 to \$52.56. The trajectory includes isolated shoulder and wrist probes, tests of conveyor direction, and repeated checks of whether the suitcase remains supported by the tray or blocked at a conveyor edge. These repeated checks indicate that online identification must capture how body--environment interactions alter the effects of control commands, with calibration continuing as the task changes those interactions.

\paragraph{Feedback and motion compensation under combined disruptions.}
Under combined disruptions, agents must jointly infer how the body responds, which feedback remains reliable, and which actions remain feasible. Under M+O, when model files are withheld and joint-state readings are corrupted, agents can isolate the faulty channel and fall back on vision: during apple harvesting with the URDF withheld and noise added to a joint reading, Claude Opus 5.5 identifies the sensor noise through repeated measurements under a fixed command, then relies on visual calibration to guide successive grasps. When model files are withheld and visual coverage is degraded, adaptation varies across models: in the forklift transport task with the URDF withheld and one camera view disabled, Claude Opus 5.5 repeatedly reorients its cameras and revises its route near obstacles before failing to complete the delivery, whereas GPT-6 Astra finishes the task under the same conditions using the remaining views. This contrast highlights the difficulty of translating a reduced set of views into a consistent estimate of alignment and clearance. Under M+E, the lowest success rate among combined conditions highlights the difficulty of inferring the embodiment's kinematics and remaining motion capabilities through interaction and using these estimates to construct a feasible strategy. The apple-harvesting trajectory illustrates the diagnostic process needed for recovery: Claude Opus 5.5 probes the telescoping stages separately and retracts one stage to test whether the lack of extension is caused by contact or a persistent restriction, then uses the remaining stages to complete the harvest. Under O+E, in drawer retrieval with a masked camera region and a locked arm joint, Claude Opus 5.5 repositions the mobile base to bring the drawer and flashlight into the arm's reachable plane, using short pull and lift tests to verify contact and grasping. These cases demonstrate selective use of reliable feedback and remaining motion capabilities, yet integrating them into a reliable control strategy remains a bottleneck under combined disruptions.

% No declarations are included.

\end{document}